\documentclass[11pt]{article}

\usepackage[margin=1in]{geometry}
\usepackage{amsmath,amssymb,amsthm,mathtools,bm}
\usepackage{booktabs}
\usepackage{enumitem}
\usepackage{microtype}
\usepackage{hyperref}
\hypersetup{hidelinks}
\usepackage[authoryear,round]{natbib}
\usepackage{multirow}
\usepackage{authblk}
\usepackage{algorithm}
\usepackage{algpseudocode}

\RequirePackage{graphicx}
\usepackage[caption=false]{subfig}

\theoremstyle{thmstyleone}%
\newtheorem{theorem}{Theorem}

\newtheorem{corollary}{Corollary}

\newtheorem{assumption}{Assumption}

\newtheorem{proposition}{Proposition}%
\theoremstyle{thmstyletwo}%
\newtheorem{remark}{Remark}%
\theoremstyle{thmstylethree}%

\newcommand{\E}{\mathbb E}
\newcommand{\Pp}{\mathbb P}
\newcommand{\R}{\mathbb R}
\newcommand{\F}{\mathcal F}
\newcommand{\G}{\mathcal G}
\newcommand{\Hh}{\mathcal H}
\newcommand{\one}{\mathbf 1}
\newcommand{\Var}{\operatorname{Var}}

\newcommand{\argmax}{\operatorname*{argmax}}
\newcommand{\expit}{\operatorname{expit}}

\title{Anytime-Valid Off-Policy Evaluation for Large Language Models}

\author[1]{Hongfu Gao}
\author[1]{Dingzi Guo}
\author[2]{Yiming Liu}
\author[1,$\ast$]{Wang Zhou}

\affil[1]{Department of Statistics and Data Science, National University of Singapore, Singapore}
\affil[2]{College of Economics, Jinan University, China}

\date{}

\begin{document}
\maketitle
{\renewcommand{\thefootnote}{$\ast$}%
 \footnotetext{Corresponding author: Wang Zhou. Email: \href{mailto:wangzhou@nus.edu.sg}{wangzhou@nus.edu.sg}}}
\abstract{
Accurate evaluation of whether a candidate model or configuration outperforms the current one is central to deploying large language models (LLMs).
Such evaluation typically relies on logged deployment data, which are collected adaptively and are costly to obtain, while practitioners monitor the results continuously.
In this paper, we propose Martingale Empirical Likelihood for Off-Policy Evaluation (MEL-OPE), a principled and efficient framework for anytime-valid inference on the candidate's value from such data.
MEL-OPE builds doubly robust scores from earlier episodes and combines them with calibration moments through predictable empirical-likelihood $e$-processes to construct confidence sequences.
Theoretically, we show that the confidence sequence remains valid under adaptive logging and optional stopping, even when the action-value estimates are not consistent.
Its log $e$-process is asymptotically equivalent to the classical profile empirical likelihood ratio after a logarithmic correction.
The variance constant in its width equals the semiparametric efficiency bound of the limiting behavior policy when the calibration features capture the action-value error.
Experiments demonstrate that MEL-OPE maintains coverage while producing narrower confidence sequences than baselines.
}
\section{Introduction}
\label{sec:intro}

Large language models (LLMs) have recently emerged as a transformative technology for productivity across many industries.
As they are widely deployed, practitioners routinely face the decision of whether a candidate model or configuration genuinely outperforms the current one \citep{choi2026amortizedoffpolicyevaluationllms}.
For example, enabling an LLM's thinking mode may improve accuracy over the non-thinking mode but consume far more tokens, raising the question of whether the gain justifies the cost.
Similarly, in retrieval-augmented generation (RAG), it is unclear whether a more sophisticated retrieval strategy improves on a simpler one.
These problems highlight the need for methods that compare candidate configurations reliably from logged data.

We formulate the assessment of candidate LLM configurations as off-policy evaluation (OPE) \citep{Thomas_Theocharous_Ghavamzadeh_2015,choi2026amortizedoffpolicyevaluationllms} in an episodic setting.
At each turn, the state is the prompt together with the conversation history, the action is the configuration used to respond, and the reward is a measure of the response.
The logged data are generated by a behavior policy that assigns each turn to a configuration with probabilities set and recorded by the deployment system.
The target policy is the configuration rule of interest, and its value is its expected discounted return per episode.
Our goal is to construct an anytime-valid confidence sequence for the target policy's value that makes efficient use of the logged data.

Achieving this goal in LLM deployment poses three challenges.
First, the behavior policy often changes during deployment.
For example, if a more sophisticated retrieval strategy appears more accurate on early queries, the system may route a larger share of later queries to it.
As a result, the logged episodes are neither independent nor identically distributed.
However, most existing OPE methods \citep{dudk_doubly_2011,Farajtabar2018,KallusUehara2019,KallusUehara2020,kallus2021optimal,choi2026amortizedoffpolicyevaluationllms,xiang2026otrope} assume a fixed behavior policy.
Second, practitioners often monitor the results continuously.
For example, they may check the accuracy gain of a new retrieval strategy after every batch of queries and adopt it once the gain appears significant.
However, most confidence intervals for OPE \citep{Thomas_Theocharous_Ghavamzadeh_2015,feng2020accountable,karampatziakis2020empirical,BibautEtAl2021,KatoEtAl2021} are valid only at a sample size fixed in advance.
Repeatedly checking them in this way inflates the error rate \citep{gao2026anytime}.
Third, each logged episode consumes inference tokens and may expose users to an inferior configuration.
The confidence sequence should therefore reach the desired precision with as few episodes as possible.
However, existing off-policy confidence sequences \citep{KarampatziakisEtAl2021,waudby2024anytime} bet on a single importance-weighted or doubly robust score.
When the reward model is misspecified, this score can have large variance, and these methods may then require many episodes to become narrow.

In this paper, we propose Martingale Empirical Likelihood for Off-Policy Evaluation (MEL-OPE) to address these challenges.
First, MEL-OPE fits the action-value functions on earlier episodes only.
The resulting doubly robust scores stay unbiased under adaptive logging, even if the fitted functions are inaccurate.
Second, it replaces the fitted multiplier in empirical likelihood with a predictable one.
This turns the likelihood ratio into a nonnegative martingale, which remains valid at any stopping time.
For a fixed direction, it is a betting martingale \citep{WaudbySmithRamdas2024,OrabonaJun2023}.
Third, it adds calibration moments \citep{Tan2010} to the scores and learns a direction from past episodes to combine them.
Rather than betting on a single score, MEL-OPE bets along this direction, which reduces variance and narrows the confidence sequence with fewer episodes.

Our theoretical analysis addresses three questions:
\begin{itemize}
  \item \textit{How does calibration improve adaptive OPE?}
  We show that the error of the fitted action-value functions enters the doubly robust score as a calibration moment that is conditionally orthogonal to the oracle score.
  Consequently, the centered score forms a martingale difference sequence under adaptive logging, and the fitted action-value functions need not be consistent.
  Calibration then reduces variance by removing the part of this error that the calibration features capture.

  \item \textit{How can empirical likelihood support anytime-valid inference?}
  We show that the resulting evidence process is a nonnegative martingale at the true value, so the confidence sequence has finite-sample coverage at arbitrary stopping times.
  Moreover, after an explicit logarithmic correction, its logarithm is asymptotically equivalent to the fixed-sample profile empirical likelihood ratio.

  \item \textit{What determines the width of the confidence sequence?}
  We show that the width is $2\{V_{\rm cal}\log n/n\}^{1/2}\{1+o_p(1)\}$, where $V_{\rm cal}$ is the optimally calibrated variance that also governs the fixed-sample empirical likelihood estimator.
  The predictable direction attains the smallest width among deterministic directions.
  When behavior policies stabilize and calibration features capture the action-value error, $V_{\rm cal}$ equals the semiparametric efficiency bound of the limiting policy.
\end{itemize}

We evaluate MEL-OPE on synthetic data and two LLM applications: comparing thinking and non-thinking modes of Qwen3.5-9B \citep{qwen3.5} on MMLU \citep{hendrycks2021mmlu} and MuSiQue \citep{trivedi-etal-2022-musique}, and comparing IRCoT \citep{trivedi-etal-2023-interleaving} with standard RAG \citep{lewis2020rag} on HotpotQA \citep{yang2018hotpotqa}.
Across all settings, MEL-OPE maintains anytime coverage at the nominal level and produces the narrowest confidence sequences among baselines.
On HotpotQA, its confidence sequence for the accuracy gain of IRCoT over standard RAG is $25.8\%$ narrower than that of the strongest baseline after $7{,}405$ episodes.

The rest of the paper is organized as follows.
Section~\ref{sec:formulation} introduces the problem formulation.
Section~\ref{sec:method} proposes MEL-OPE, which combines calibrated doubly robust scores with martingale empirical likelihood.
Section~\ref{sec:theory} establishes its anytime validity, optimal calibration, and confidence-sequence width.
Section~\ref{sec:synthetic} evaluates MEL-OPE in synthetic studies, and Section~\ref{sec:real} applies it to LLM reasoning and retrieval-augmented generation.
Section~\ref{sec:conclusion} concludes the article.
Proofs and additional experimental details are deferred to the Supplementary Material.

\section{Problem Formulation}
\label{sec:formulation}

In this study, we consider off-policy evaluation (OPE) in an episodic setting with a fixed horizon of $H$ decision steps.
In episode $i$, at step $t=0,\ldots,H-1$, let $S_{i,t}\in\mathcal S$ denote the current state, $A_{i,t}\in\mathcal A$ the action, and $R_{i,t}\in\mathbb R$ the reward.
We observe the logged data $\mathcal D_n=(O_1,\ldots,O_n)$, where $O_i=(S_{i,0},A_{i,0},R_{i,0},\ldots,S_{i,H-1},A_{i,H-1},R_{i,H-1},S_{i,H})$ is the full trajectory of episode $i$.
The within-episode history available before action $A_{i,t}$ is $\Hh_{i,t}=\bigl((S_{i,s},A_{i,s},R_{i,s})_{s=0}^{t-1},\,S_{i,t}\bigr)$, with $\Hh_{i,0}=S_{i,0}$.
Let $\F_i=\sigma(\F_0,O_1,\ldots,O_i)$ denote the information after $i$ episodes, where $\F_0$ is the information available before data collection.
The environment is fixed across episodes. 
The initial state $S_{i,0}$ is independent of $\F_{i-1}$ with a common distribution $\mu_0$.
The conditional distribution of $(R_{i,t},S_{i,t+1})$ given $(\F_{i-1},\Hh_{i,t},A_{i,t})$ depends only on $(\Hh_{i,t},A_{i,t})$ through a kernel $P_t$ shared by all episodes.
In contrast, the behavior policy may change as data accumulate.
In episode $i$, actions are drawn as $A_{i,t}\sim b_{i,t}(\cdot\mid\Hh_{i,t},\F_{i-1})$ with probabilities that are recorded exactly by the system, so the policy may depend on all earlier episodes.

Our goal is to construct a confidence sequence for the expected discounted return of a fixed target policy $\pi=\{\pi_t\}_{t=0}^{H-1}$ in the same environment.
Let $\E^\pi$ denote expectation under this policy, and let $R_t$ be the reward at step $t$ of a trajectory it generates.
For a discount factor $\gamma\in[0,1]$, the target value is
\begin{equation}
    \theta_0 = \E^\pi\!\left[\sum_{t=0}^{H-1}\gamma^t R_t\right].
\end{equation}
For a history $h$ at step $t$, let $Q_t^\pi(h,a)$ be the expected discounted return from that step onward if action $a$ is taken now and $\pi$ is followed thereafter.
If $\pi$ also chooses the current action, the expected return is $V_t^\pi(h)=\sum_{a\in\mathcal A}\pi_t(a\mid h)Q_t^\pi(h,a)$, with $V_H^\pi=0$.
Averaging the initial value over $S_0$ gives $\theta_0=\E^\pi[V_0^\pi(S_0)]$.

A confidence sequence is a sequence of sets $(\mathcal C_n)_{n\ge1}$, where $\mathcal C_n$ is computed from $\mathcal D_n$ and updated after each episode, such that
\begin{equation}
  \Pp(\theta_0\in\mathcal C_n \text{ for all } n\ge 1)\ge 1-\alpha
\end{equation}
for a prescribed error level $\alpha\in(0,1)$.
This guarantee, known as anytime validity, implies $\Pp(\theta_0\in\mathcal C_\tau)\ge 1-\alpha$ for any almost surely finite stopping time $\tau$ with respect to $(\F_n)_{n\ge 0}$, so the analyst may monitor $\mathcal C_n$ continuously and stop data collection at any data-dependent time.
We measure precision after episode $n$ by
\begin{equation}
  \mathrm{Width}_n=\sup\mathcal C_n-\inf\mathcal C_n.
\end{equation}
Among anytime-valid confidence sequences, we seek one that attains a prescribed width with the fewest episodes.

\section{Methodology}
\label{sec:method}

We propose MEL-OPE, which constructs an anytime-valid confidence sequence for $\theta_0$ from adaptively collected episodes.
We first build doubly robust scores with calibration moments, then turn empirical likelihood into a nonnegative martingale, and finally choose a direction that makes the confidence sequence narrow.

\subsection{Predictable Doubly Robust Scores}
\label{sec:DR}
Since the logged episodes are generated by the behavior policies $b_{i,t}$ rather than the target policy $\pi$, we reweight them to correct for this distribution shift.
For episode $i$ and step $t$, define the one-step importance ratio $\rho_{i,t}$ and the cumulative importance weight $W_{i,t}$ by
\begin{equation}
  \rho_{i,t}
  =\frac{\pi_t(A_{i,t}\mid\Hh_{i,t})}
         {b_{i,t}(A_{i,t}\mid\Hh_{i,t},\F_{i-1})},
  \qquad
  W_{i,t}=\prod_{s=0}^{t}\rho_{i,s},
  \qquad
  W_{i,-1}=1.
  \label{eq:importance-weights}
\end{equation}
The per-decision importance-sampling score $\sum_{t=0}^{H-1}\gamma^t W_{i,t}R_{i,t}$ has conditional mean $\theta_0$ given $\F_{i-1}$.
Multiplying the importance ratios can assign large weights to rewards in a few episodes, leading to high variance.

To reduce this variance, we estimate the action-value functions $Q_t^\pi$ from earlier episodes and apply importance weights only to the prediction errors.
Starting from $v_{i-1,H}=0$, we work backward over $t=H-1,\ldots,0$.
At step $t$, we fit $q_{i-1,t}$ by regressing $R_{j,t}+\gamma v_{i-1,t+1}(\Hh_{j,t+1})$ on $(\Hh_{j,t},A_{j,t})$ over episodes $j<i$, and set
\begin{equation}
  v_{i-1,t}(h)
  =\sum_{a\in\mathcal A}\pi_t(a\mid h)\,q_{i-1,t}(h,a).
  \label{eq:working-v}
\end{equation}

After observing episode $i$, we start from the fitted initial value $v_{i-1,0}(S_{i,0})$.
We then add the prediction error at each step with weight $\gamma^t W_{i,t}$.
The doubly robust score is
\begin{equation}
  \Psi_i(q) = v_{i-1,0}(S_{i,0}) + \sum_{t=0}^{H-1} \gamma^t W_{i,t}\bigl[R_{i,t} + \gamma v_{i-1,t+1}(\Hh_{i,t+1}) - q_{i-1,t}(\Hh_{i,t},A_{i,t})\bigr].
  \label{eq:DR-score}
\end{equation}
Because $q_{i-1}$ is fitted only on earlier episodes, $\E[\Psi_i(q)\mid\F_{i-1}]=\theta_0$ holds under adaptive logging regardless of its accuracy (Proposition~\ref{prop:DR-calibration}).

\subsection{Calibration Moments}
\label{sec:calibration}
The variance of $\Psi_i(q)$ depends on how well $q_{i-1}$ approximates $Q^\pi$.
We introduce calibration moments to reduce this variance while preserving the conditional mean $\theta_0$ of the score.
Let $f_{i-1,t}(h,a)\in\mathbb R^r$ be a bounded feature vector chosen before episode $i$ using only $\F_{i-1}$.
Its average under the target policy at history $h$ is $\bar f_{i-1,t}(h) = \sum_{a\in\mathcal A}\pi_t(a\mid h)f_{i-1,t}(h,a).$
At each step, we compare the importance-weighted feature of the observed action with this target-policy average.
The calibration moment for episode $i$ is
\begin{equation}
  C_i(f)=\sum_{t=0}^{H-1}\gamma^t W_{i,t-1}\left[\rho_{i,t}f_{i-1,t}(\Hh_{i,t},A_{i,t})- \bar f_{i-1,t}(\Hh_{i,t})\right].
  \label{eq:calibration-operator}
\end{equation}
The two terms in brackets have the same conditional mean given the information available before action $A_{i,t}$.
It follows that $\E[C_i(f)\mid\F_{i-1}]=0$ (Proposition~\ref{prop:DR-calibration}).
Thus subtracting $c^\top C_i(f)$ from $\Psi_i(q)$ preserves its conditional mean for any fixed coefficient vector $c$.

The connection to prediction error is exact. Let $\Psi_i(Q^\pi)$ denote the score obtained by replacing the fitted action-value functions with the true ones.
Applying the same calibration operator to the scalar error functions $e_{i-1,t}=Q_t^\pi-q_{i-1,t}$ gives $\Psi_i(q)-\Psi_i(Q^\pi)=C_i(e)$ pathwise (Proposition~\ref{prop:DR-calibration}).
Hence calibration can remove the part of the action-value error that lies in the linear span of the calibration moments.

\subsection{Martingale Empirical-Likelihood Confidence Sequence}
\label{sec:mel}
Let $\Theta$ be a compact interval of candidate values that is fixed before data collection and contains $\theta_0$ in its interior, for example $\Theta=[-K,K]$ for any $K>K_R\sum_{t}\gamma^t$, where $K_R$ is the reward bound in Assumption~\ref{ass:bounded}.
For each $\theta\in\Theta$, define
\begin{equation}
  G_i(\theta)  =
  \begin{pmatrix}
    \Psi_i(q)-\theta\\
    C_i(f)
  \end{pmatrix}.
  \label{eq:moment-vector}
\end{equation}
By the conditional mean properties of the two components,
\begin{equation}
  \E[G_i(\theta_0)\mid\F_{i-1}]=0.
  \label{eq:martingale-difference}
\end{equation}
Thus $(G_i(\theta_0))_{i\ge1}$ is a martingale difference sequence with respect to $(\F_i)_{i\ge0}$, even though the behavior policy changes across episodes (Proposition~\ref{prop:DR-calibration}).

For a fixed sample of $n$ episodes, empirical likelihood assigns probability weights to the episodes so that their weighted moment vector is zero.
The empirical likelihood ratio is
\begin{equation}
  \mathcal R_n(\theta)
  =
  \max\left\{
    \prod_{i=1}^n(np_i)
    \;\middle|\;
    p_i\ge0,\quad
    \sum_{i=1}^n p_i=1,\quad
    \sum_{i=1}^n p_iG_i(\theta)=0
  \right\},
  \label{eq:EL}
\end{equation}
with $\mathcal R_n(\theta)=0$ if the constraints are infeasible.
The dual representation is
\begin{equation}
  \frac{1}{\mathcal R_n(\theta)}
  =
  \prod_{i=1}^n\{1+\widehat\lambda_n(\theta)^\top G_i(\theta)\},
  \qquad
  \widehat\lambda_n(\theta)
  =
  \argmax_{\lambda}\sum_{i=1}^n\log\{1+\lambda^\top G_i(\theta)\}.
  \label{eq:EL-product}
\end{equation}
The multiplier $\widehat\lambda_n(\theta)$ is fitted using all $n$ episodes and applied to every factor in \eqref{eq:EL-product}.
Refitting it after a new episode therefore changes the factors for earlier episodes as well.
For sequential inference, we instead choose the multiplier for episode $i$ using only episodes $1,\ldots,i-1$.

Let $\widehat a_{i-1}(\theta)\in\R^{r+1}$ be any direction determined by $\F_{i-1}$ with $\|\widehat a_{i-1}(\theta)\|\le K_a$ for a prescribed constant $K_a>0$.
After observing episode $i$, define the scalar score
\begin{equation}
  L_i(\theta)=\widehat a_{i-1}(\theta)^\top G_i(\theta).
  \label{eq:scalar-score}
\end{equation}
Under the boundedness conditions of Assumption~\ref{ass:bounded}, $\|G_i(\theta)\|$ is uniformly bounded over $i\ge1$ and $\theta\in\Theta$.
Let $K_G$ denote such a bound, which is a deterministic constant computable from $H$, $\gamma$, $\Theta$ and the constants in Assumption~\ref{ass:bounded}. 
Set $K_L=K_aK_G$, fix $\eta\in(0,1)$, and let $\mathcal B=[-\eta/K_L,\eta/K_L]$.
In place of $\widehat\lambda_n(\theta)$ in \eqref{eq:EL-product}, we use the predictable multiplier $\lambda_i(\theta,\beta)=\beta\,\widehat a_{i-1}(\theta)$ for each $\beta\in\mathcal B$.
The dual factor becomes $1+\lambda_i(\theta,\beta)^\top G_i(\theta)=1+\beta L_i(\theta)\ge1-\eta>0$, and we accumulate these factors in the running product
\begin{equation}
  M_n(\theta,\beta)=\prod_{i=1}^n\{1+\beta L_i(\theta)\},
  \qquad M_0(\theta,\beta)=1.
  \label{eq:EL-martingale}
\end{equation}
This has the same product form as $1/\mathcal R_n(\theta)$, but each multiplier is $\F_{i-1}$-measurable and is never revised.
At $\theta=\theta_0$, \eqref{eq:martingale-difference} therefore gives $\E[1+\beta L_n(\theta_0)\mid\F_{n-1}]=1$, so
\begin{equation}
  \E[M_n(\theta_0,\beta)\mid\F_{n-1}]=M_{n-1}(\theta_0,\beta),
  \label{eq:martingale-property}
\end{equation}
and $M_n(\theta_0,\beta)$ is a nonnegative martingale for each $\beta\in\mathcal B$.
For a given direction, $M_n(\theta,\beta)$ is the wealth of a bettor who stakes a fraction $\beta$ on the scalar score $L_i(\theta)$, as in \citet{WaudbySmithRamdas2024}.
The empirical likelihood view determines what to bet on.
To first order, $\widehat\lambda_n(\theta)$ in \eqref{eq:EL-product} equals the inverse sample second moment of $G_i(\theta)$ applied to their average, and the part of this average that depends on $\theta$ is $-(\theta-\theta_0)e_1$.
For $\theta$ near $\theta_0$, the multiplier thus moves, to first order, along $\Omega^{-1}e_1$, where $\Omega$ is the limiting covariance of $G_i(\theta_0)$ in Assumption~\ref{ass:stable}.
Section~\ref{sec:direction} shows that betting along a predictable estimate of this direction yields optimal calibration.

We average the running products over a mixing distribution $\varpi$ on $\mathcal B$ and retain candidates whose mixture value is strictly below $1/\alpha$.
After episode $n$, we report
\begin{equation}
  E_n(\theta)=\int_{\mathcal B}M_n(\theta,\beta)\,\varpi(d\beta),
  \qquad
  \mathcal C_n=\{\theta\in\Theta:E_n(\theta)<1/\alpha\}.
  \label{eq:eprocess-CS}
\end{equation}
Theorem~\ref{thm:validity} shows that $E_n(\theta_0)$ is a nonnegative martingale starting at one and hence $\mathcal C_n$ has anytime-valid coverage.
In practice, $E_n(\theta)$ is evaluated on a finite grid of $\Theta$, and the endpoints of $\mathcal C_n$ are located by linear interpolation of $\log E_n(\theta)$ between adjacent grid points.
If $\mathcal C_n=\emptyset$, we report it as empty.

\subsection{Width-Optimal Predictable Direction}
\label{sec:direction}

Any predictable direction gives a valid confidence sequence, but the direction determines its width: the less noisy $L_i(\theta)$ is, the faster wrong values of $\theta$ are excluded.
The width-optimal direction is
\begin{equation}
  a^*=\frac{\Omega^{-1}e_1}{\{e_1^\top\Omega^{-1}e_1\}^{1/2}},
  \qquad
  u^*=\frac{a^*}{\|a^*\|},
  \label{eq:efficient-profile-direction}
\end{equation}
where $\Omega$ is the limiting average conditional covariance of $G_i(\theta_0)$ in Assumption~\ref{ass:stable} and $e_1=(1,0,\ldots,0)^\top$ (Remark~\ref{rem:direction-optimality}).
The score $(a^*)^\top G_i(\theta)$ is the doubly robust score adjusted by the variance-minimizing calibration coefficient (see \eqref{eq:efficient-calibrated-score}), so this direction performs the optimal calibration automatically.

Since $\Omega$ is unknown, we estimate $u^*$ from episodes $j<i$.
For $i>i_0$, with a ridge sequence $\delta_m\downarrow0$,
\begin{equation}
  \widehat\Omega_{i-1}(\theta)=\frac{1}{i-1}\sum_{j=1}^{i-1}G_j(\theta)G_j(\theta)^\top+\delta_{i-1}I,
  \qquad
  \widehat a_{i-1}(\theta)=\frac{\widehat\Omega_{i-1}(\theta)^{-1}e_1}{\|\widehat\Omega_{i-1}(\theta)^{-1}e_1\|},
  \label{eq:predictable-direction-raw}
\end{equation}
and $\widehat a_{i-1}(\theta)=e_1$ for the first $i_0$ episodes.
All directions have unit norm, so $K_a=1$.
$K_a$ affects the procedure only through $K_L$ and hence $\mathcal B$.
This direction is predictable and approaches $u^*$ as data accumulate (Proposition~\ref{prop:predictable-direction}).
The complete procedure is summarized in Algorithm~1 of the Supplementary Material.

\section{Theoretical Guarantees}
\label{sec:theory}
We begin with two assumptions on the logged episodes and the adaptive behavior policies.
The first assumption bounds the moments and ensures overlap between the target and behavior policies.

\begin{assumption}
\label{ass:bounded}
The horizon $H$ and the calibration dimension $r$ are fixed.
There exist constants $K_R,K_\rho,K_q,K_f<\infty$ such that, almost surely for all $i$ and $t$, $|R_{i,t}|\le K_R$, $\pi_t(a\mid h)\le K_\rho\, b_{i,t}(a\mid h,\F_{i-1})$ for all $(h,a)$, $\sup_{h,a}|q_{i-1,t}(h,a)|\le K_q$, and $\sup_{h,a}\|f_{i-1,t}(h,a)\|\le K_f$.
\end{assumption}

The bounds on rewards and importance ratios restrict the data, whereas the bounds on $q_{i-1}$ and $f_{i-1}$ can always be ensured by truncation.
Together with compactness of $\Theta$, they imply the uniform bound $\sup_{i\ge1,\theta\in\Theta}\|G_i(\theta)\|\le K_G$ used in Section~\ref{sec:mel}.
Recall the error $e_{i-1,t}$ from Section~\ref{sec:calibration}, and let $\phi_i^\pi=\Psi_i(Q^\pi)-\theta_0$ denote the centered oracle score.
Since the behavior policy changes across episodes, the moments are not identically distributed, and our asymptotic results require their conditional covariance to stabilize on average.

\begin{assumption}
\label{ass:stable}
There exist an $\F_\infty$-measurable random matrix $\Omega$ with $\lambda_{\min}(\Omega)\ge\kappa_0$ almost surely for a constant $\kappa_0>0$, and an $\F_\infty$-measurable random variable $V_{\rm or}$, such that $\frac1n\sum_{i=1}^n\E\bigl[G_i(\theta_0)G_i(\theta_0)^\top\mid\F_{i-1}\bigr]\xrightarrow{p}\Omega$ and $\frac1n\sum_{i=1}^n\E\bigl[(\phi_i^\pi)^2\mid\F_{i-1}\bigr]\xrightarrow{p}V_{\rm or}$, where $\F_\infty=\sigma(\cup_{i\ge0}\F_i)$.
\end{assumption}

The limit $\Omega$ may be random, accommodating designs where early observations steer logging toward one of several limits.
We say $Y_n$ converges stably in distribution to $Y$, written $Y_n\xrightarrow{d\text{-st}}Y$, if $\E\{g(Y_n)\one_F\}\to\E\{g(Y)\one_F\}$ for every bounded continuous $g$ and every $F\in\F_\infty$ \citep{HallHeyde1980}.

\subsection{Martingale Structure and Validity}
\label{sec:theory-validity}

In this subsection, we establish the validity of empirical likelihood inference under adaptive logging.
Since the behavior policy $b_{i,t}$ depends on the previous episodes through $\F_{i-1}$, the logged episodes are dependent.
The key to handling this dependence is that the moment vector $G_i(\theta_0)$ remains a martingale difference sequence, as established in the following proposition.

\begin{proposition}
\label{prop:DR-calibration}
Under Assumption~\ref{ass:bounded}, for every predictable $q_{i-1}$ and $f_{i-1}$,
\begin{gather}
  \E[\Psi_i(q)\mid\F_{i-1}]=\theta_0,
  \qquad
  \E[C_i(f)\mid\F_{i-1}]=0,
  \label{eq:DR-unbiased}\\
  \Psi_i(q)=\Psi_i(Q^\pi)+C_i(e),
  \qquad
  \E\bigl[\phi_i^\pi C_i(f)^\top\mid\F_{i-1}\bigr]=0,
  \label{eq:exact-calibration-identity}
\end{gather}
where the first identity in \eqref{eq:exact-calibration-identity} holds pathwise.
Consequently, $\E[G_i(\theta_0)\mid\F_{i-1}]=0$, so $(G_i(\theta_0))_{i\ge1}$ is a martingale difference sequence with respect to $(\F_i)_{i\ge0}$.
\end{proposition}

The pathwise identity explains why $q_{i-1}$ need not be accurate.
The estimation error $e$ enters the score only through $C_i(e)$.
Since $C_i(e)$ has conditional mean zero, this error affects variance but not bias.
As is standard for doubly robust scores with known propensities and predictable nuisances \citep{KatoEtAl2021,BibautEtAl2021}, no consistency of $q_{i-1}$, sample splitting, or asymptotic approximation is required.

We first use this martingale difference structure to study the fixed-sample empirical likelihood ratio $\mathcal R_n(\theta)$ in \eqref{eq:EL}.
Let $\widehat\theta_{\rm EL}\in\argmax_{\theta\in\Theta}\mathcal R_n(\theta)$ denote the empirical likelihood estimator.
The next proposition shows that the likelihood ratio statistics retain their chi-squared limits under adaptive logging.

\begin{proposition}
\label{prop:EL-Wilks}
Suppose Assumptions~\ref{ass:bounded} and~\ref{ass:stable} hold and $\theta_0$ is an interior point of $\Theta$. Then
\begin{equation}
  -2\log\mathcal R_n(\theta_0)\xrightarrow{d}\chi^2_{r+1},
  \quad
  -2\log\frac{\mathcal R_n(\theta_0)}{\mathcal R_n(\widehat\theta_{\rm EL})}\xrightarrow{d}\chi^2_1,
  \quad
  -2\log\mathcal R_n(\widehat\theta_{\rm EL})\xrightarrow{d}\chi^2_r,
  \label{eq:Wilks}
\end{equation}
and the limits of the last two statistics are independent.
\end{proposition}

The first statistic in \eqref{eq:Wilks} equals the sum of the other two, splitting the joint test of all $r+1$ moment conditions into a one-dimensional part for the policy value and an $r$-dimensional part for the calibration moments.
The latter can be used to check whether the calibration moments are compatible with the data.
The former yields, at a sample size $n$ fixed in advance, the asymptotic $(1-\alpha)$ confidence interval
\begin{equation}
  \mathcal C_n^{\rm EL}
  =\Bigl\{\theta\in\Theta:
  -2\log\frac{\mathcal R_n(\theta)}{\mathcal R_n(\widehat\theta_{\rm EL})}
  \le\chi^2_{1,1-\alpha}\Bigr\},
  \label{eq:fixed-sample-CS}
\end{equation}
without estimating any variance.

The interval \eqref{eq:fixed-sample-CS} is valid only at one prespecified $n$.
If it is recomputed after every episode and the analyst stops once it looks favorable, its coverage falls below $1-\alpha$.
MEL-OPE avoids this by using the predictable multipliers of Section~\ref{sec:mel}, whose running product is a nonnegative martingale under $H_\theta:\theta_0=\theta$.
The following theorem shows that this yields a confidence sequence valid at all $n$ simultaneously.

\begin{theorem}
\label{thm:validity}
Suppose Assumption~\ref{ass:bounded} holds, and let $\widehat a_{i-1}(\theta)$ be any $\F_{i-1}$-measurable direction with $\|\widehat a_{i-1}(\theta)\|\le K_a$.
For every $\theta\in\Theta$, under $H_\theta$, $\{M_n(\theta,\beta)\}_{n\ge0}$ is a nonnegative martingale with initial value one for each $\beta\in\mathcal B$, and so is $\{E_n(\theta)\}_{n\ge0}$.
Consequently, for every $0<\alpha<1$,
\begin{equation}
  \Pp_\theta\Bigl\{\sup_{n\ge1}E_n(\theta)\ge\alpha^{-1}\Bigr\}\le\alpha,
  \label{eq:profile-ville}
\end{equation}
so $\mathcal C_n$ in \eqref{eq:eprocess-CS} is a $(1-\alpha)$ confidence sequence and $\Pp(\theta_0\in\mathcal C_\tau)\ge1-\alpha$ for every almost surely finite stopping time $\tau$.
\end{theorem}

\begin{remark}
\label{rem:vector-eprocess}
Theorem~\ref{thm:validity} does not require reducing $G_i(\theta)$ to a scalar.
Mixing $\prod_{i=1}^n\{1+\lambda^\top G_i(\theta)\}$ with respect to a fixed probability measure supported on $\{\lambda\in\R^{r+1}:\|\lambda\|\le\eta/K_G\}$ also gives a nonnegative martingale under $H_\theta$ and hence a valid confidence sequence.
MEL-OPE instead bets along the single direction $\widehat a_{i-1}(\theta)$, because only $\theta_0$ is of interest and spreading the bets over all $r+1$ directions dilutes the evidence about it: the mixture over an $(r+1)$-dimensional ball pays the Laplace penalty $\frac{r+1}{2}\log n$ instead of $\frac12\log n$, which inflates the leading width by a factor of $\sqrt{r+1}$ as $n\to\infty$.
At moderate $n$ the constant terms reduce this factor.
\end{remark}

\subsection{Optimal Calibration}
\label{sec:theory-calibration}

We next identify the best achievable variance and show that both the fixed-sample empirical likelihood estimator and the scalar scores of MEL-OPE attain it.

By Proposition~\ref{prop:DR-calibration}, for any fixed $c\in\R^r$ the calibrated score $\Psi_i(q)-\theta_0-c^\top C_i(f)$ has conditional mean zero, so the choice of $c$ affects only its variance.
Combining the pathwise identity in \eqref{eq:exact-calibration-identity} with the linearity of $C_i$ gives
\begin{equation}
  \Psi_i(q)-\theta_0-c^\top C_i(f)=\phi_i^\pi+C_i(e-c^\top f).
  \label{eq:calibrated-score-split}
\end{equation}
By the orthogonality in \eqref{eq:exact-calibration-identity}, the two terms on the right are conditionally uncorrelated, which yields the variance decomposition
\begin{equation}
  \E\bigl[\{\Psi_i(q)-\theta_0-c^\top C_i(f)\}^2\mid\F_{i-1}\bigr]
  =\E\bigl[(\phi_i^\pi)^2\mid\F_{i-1}\bigr]+\E\bigl[C_i(e-c^\top f)^2\mid\F_{i-1}\bigr].
  \label{eq:variance-decomposition}
\end{equation}

The first term is the conditional variance of the oracle score and does not depend on $c$.
The second term measures how well $c^\top f$ approximates the error $e$.
In particular, if $e_{i-1,t}=c_0^\top f_{i-1,t}$ for all $t$, then \eqref{eq:calibrated-score-split} shows that calibration with $c_0$ recovers the oracle score $\phi_i^\pi$ exactly.

Since the conditional variances differ across episodes, we compare coefficients through their long-run averages.
Partition the matrix $\Omega$ of Assumption~\ref{ass:stable} according to the two components of $G_i(\theta_0)$,
\begin{equation}
  \Omega=
  \begin{pmatrix}
    \sigma_\Psi^2 & \xi^\top\\
    \xi & \Omega_C
  \end{pmatrix},
  \qquad
  c^*=\Omega_C^{-1}\xi,
  \qquad
  V_{\rm cal}=\sigma_\Psi^2-\xi^\top\Omega_C^{-1}\xi,
  \label{eq:calibrated-variance}
\end{equation}
where $\sigma_\Psi^2$, $\Omega_C$ and $\xi$ are the long-run average conditional variance of $\Psi_i(q)-\theta_0$, that of $C_i(f)$, and their covariance.
In terms of these blocks, the long-run average conditional variance of the calibrated score is the quadratic function $\sigma_\Psi^2-2c^\top\xi+c^\top\Omega_C c$, which is minimized at $c^*$ with minimum $V_{\rm cal}$.
Averaging \eqref{eq:variance-decomposition} over episodes expresses the same variance as the oracle variance plus a calibration loss, which gives the following characterization of $V_{\rm cal}$.

\begin{proposition}
\label{prop:efficiency-decomposition}
Suppose Assumption~\ref{ass:bounded} holds and let $c\in\R^r$ be fixed. 
Then \eqref{eq:variance-decomposition} holds for every $i$. 
If Assumption~\ref{ass:stable} holds, then the calibration loss $\Gamma(c)=\operatorname*{plim}_{n\to\infty}\frac1n\sum_{i=1}^n\E\bigl[C_i(e-c^\top f)^2\mid\F_{i-1}\bigr]$ exists, and the long-run average conditional variance of the calibrated score equals $V_{\rm or}+\Gamma(c)$, so that $V_{\rm cal}=V_{\rm or}+\Gamma(c^*)$.
\end{proposition}

Hence $V_{\rm cal}\le\sigma_\Psi^2$, and $V_{\rm cal}=V_{\rm or}$ if and only if $\Gamma(c^*)=0$, that is, if the features asymptotically capture the error $e$.
In particular, the fitted action-value functions need not be consistent for calibration to attain the oracle variance.

Computing $c^*$ requires the unknown matrix $\Omega$.
The next two results show that neither procedure needs to estimate it separately.
We begin with the fixed-sample empirical likelihood estimator.

\begin{proposition}
\label{prop:EL-normality}
Under the conditions of Proposition~\ref{prop:EL-Wilks},
\begin{equation}
  \sqrt n(\widehat\theta_{\rm EL}-\theta_0)
  =\frac{1}{\sqrt n}\sum_{i=1}^n\bigl\{\Psi_i(q)-\theta_0-(c^*)^\top C_i(f)\bigr\}+o_p(1),
  \label{eq:EL-linear-representation}
\end{equation}
and then $\sqrt n(\widehat\theta_{\rm EL}-\theta_0)\xrightarrow{d\text{-st}}V_{\rm cal}^{1/2}N_1$, where $N_1\sim N(0,1)$ is independent of $\F_\infty$.
\end{proposition}

Thus $\widehat\theta_{\rm EL}$ is asymptotically equivalent to the doubly robust estimator calibrated with $c^*$.
To relate $V_{\rm cal}$ to a classical benchmark, consider a fixed behavior policy $b=\{b_t\}_{t=0}^{H-1}$.
In the nonparametric history-dependent model with $b$ known, the efficient influence function for $\theta_0$ is $\Psi(Q^\pi)-\theta_0$ \citep{KallusUehara2020}, and the semiparametric efficiency bound is
\begin{equation}
  V_{\rm eff}(b)
  =\Var\{V_0^\pi(S_0)\}
  +\sum_{t=0}^{H-1}\gamma^{2t}\,\E_b\bigl[W_t^2\,\Var\{R_t+\gamma V_{t+1}^\pi(\Hh_{t+1})\mid\Hh_t,A_t\}\bigr].
  \label{eq:efficiency-bound}
\end{equation}
The proof of Corollary~\ref{cor:stabilized-efficiency} derives the oracle score variance and shows that, when the adaptive behavior policies stabilize to $b$, the average conditional oracle variance converges to $V_{\rm eff}(b)$.

\begin{corollary}
\label{cor:stabilized-efficiency}
Suppose Assumptions~\ref{ass:bounded} and~\ref{ass:stable} hold, the behavior policies stabilize to a possibly random, $\F_\infty$-measurable policy $b$ in the sense that $\sup_{h,a}|b_{i,t}(a\mid h,\F_{i-1})-b_t(a\mid h)|\xrightarrow{p}0$ for every $t$, and $\frac1n\sum_{i=1}^n\E[C_i(e-c_0^\top f)^2\mid\F_{i-1}]\xrightarrow{p}0$ for some $c_0\in\R^r$.
Then $V_{\rm or}=V_{\rm eff}(b)$, $\Gamma(c^*)=0$, and hence $V_{\rm cal}=V_{\rm eff}(b)$.
\end{corollary}

Under the conditions of Proposition~\ref{prop:EL-normality} and Corollary~\ref{cor:stabilized-efficiency}, $\sqrt n(\widehat\theta_{\rm EL}-\theta_0)\xrightarrow{d\text{-st}}V_{\rm eff}(b)^{1/2}N_1$.
MEL-OPE achieves the same calibration through its predictable direction.
By the block inverse formula, the efficient direction $a^*$ in \eqref{eq:efficient-profile-direction} satisfies
\begin{equation}
(a^*)^\top G_i(\theta_0)=\frac{\Psi_i(q)-\theta_0-(c^*)^\top C_i(f)}{\sqrt{V_{\rm cal}}}.
  \label{eq:efficient-calibrated-score}
\end{equation}
The next proposition shows that the predictable direction of Section~\ref{sec:direction} learns $u^*$.

\begin{proposition}
\label{prop:predictable-direction}
Suppose Assumptions~\ref{ass:bounded} and~\ref{ass:stable} hold, $\delta_m>0$, $\delta_m\downarrow0$ and $i_0<\infty$.
Let $u^*=\Omega^{-1}e_1/\|\Omega^{-1}e_1\|$ and $s^2=(u^*)^\top\Omega u^*$.
Then $\widehat a_{i-1}(\theta_0)\xrightarrow{p}u^*$, and the scalar scores $L_i(\theta_0)=\widehat a_{i-1}(\theta_0)^\top G_i(\theta_0)$ satisfy
\begin{equation}
  \frac1{\sqrt n}\sum_{i=1}^nL_i(\theta_0)=\frac1{\sqrt n}\sum_{i=1}^n(u^*)^\top G_i(\theta_0)+o_p(1),
  \qquad
  \frac1n\sum_{i=1}^nL_i(\theta_0)^2\xrightarrow{p}s^2.
  \label{eq:learned-score-expansion}
\end{equation}
\end{proposition}

Since $u^*=a^*/\|a^*\|$, \eqref{eq:efficient-calibrated-score} and Proposition~\ref{prop:predictable-direction} show that the scalar scores of MEL-OPE are asymptotically the optimally calibrated score up to the positive scale $\|a^*\|^{-1}=s$, which the mixture over $\beta$ absorbs.
The asymptotic precision of both the fixed-sample estimator and MEL-OPE is governed by the same variance $V_{\rm cal}$.

\subsection{Width}
\label{sec:theory-width}

In this subsection, we derive the width of the confidence sequence.
A candidate value $\theta$ is excluded once $E_n(\theta)$ reaches $1/\alpha$, so the width is determined by how quickly $E_n(\theta)$ grows when $\theta\ne\theta_0$.
We first compare $E_n(\theta_0)$ with the profile empirical likelihood ratio of Proposition~\ref{prop:EL-Wilks}.

\begin{theorem}
\label{thm:profile-bridge}
Suppose the conditions of Propositions~\ref{prop:EL-Wilks} and~\ref{prop:predictable-direction} hold, and the mixing distribution $\varpi$ has a density $\omega$ that is continuous and positive at zero.
Let $C_{\varpi}=2\log\omega(0)+\log(2\pi)-\log s^2$, which is random through $s^2$ when $\Omega$ is random. Then
\begin{equation}
  2\log E_n(\theta_0)+\log n-C_{\varpi}
  =-2\log\frac{\mathcal R_n(\theta_0)}{\mathcal R_n(\widehat\theta_{\rm EL})}+o_p(1).
  \label{eq:profile-bridge}
\end{equation}
\end{theorem}

Theorem~\ref{thm:profile-bridge} relates the log mixture at $\theta_0$ to the fixed-sample profile statistic.
The identity is a Laplace approximation of the mixture, similar to the classical link between normal-mixture boundaries and likelihood ratios \citep{HowardEtAl2021}.
What it adds here concerns the $r$ calibration constraints.
The fixed-sample procedure profiles them out by maximization, whereas MEL-OPE does so sequentially through the learned direction.
Both procedures therefore pay the calibrated variance $V_{\rm cal}$ rather than $\sigma_\Psi^2$.
To determine the width of $\mathcal C_n$, we study the mixture uniformly over candidate values near $\theta_0$ and show that the retained values lie within a neighborhood of radius $\sqrt{V_{\rm cal}\log n/n}$ to first order.

\begin{theorem}
\label{thm:width}
Suppose the conditions of Theorem~\ref{thm:profile-bridge} hold and $\alpha\in(0,1)$ is fixed. 
For the predictable direction defined in Section~\ref{sec:direction},
\begin{equation}
  \mathrm{Width}_n =2\sqrt{\frac{V_{\rm cal}\log n}{n}}\,\{1+o_p(1)\}.
  \label{eq:width}
\end{equation}
\end{theorem}

For comparison, Propositions~\ref{prop:EL-Wilks} and~\ref{prop:EL-normality} imply that the fixed-sample interval \eqref{eq:fixed-sample-CS} has width $2z_{1-\alpha/2}\sqrt{V_{\rm cal}/n}\,\{1+o_p(1)\}$.
Both widths are governed by the same variance $V_{\rm cal}$.
The confidence sequence is wider by a factor of order $\sqrt{\log n}$, which is the price this mixture construction pays for coverage at all $n$ simultaneously.
At moderate $n$, the omitted constant $2\log(1/\alpha)-C_\varpi$ is comparable to $\log n$ and also affects the width.
Mixtures that vary with $n$, such as stitched boundaries, can reduce this factor to order $\sqrt{\log\log n}$ \citep{HowardEtAl2021}.
We use a fixed mixture for its simple connection with profile empirical likelihood.

\begin{remark}
\label{rem:direction-optimality}
The same argument shows that a deterministic direction $a$ with $a^\top e_1\ne0$ and $\|a\|\le K_a$ yields width $2\{V(a)\log n/n\}^{1/2}\{1+o_p(1)\}$, where $V(a)=a^\top\Omega a/(a^\top e_1)^2$.
By the Cauchy--Schwarz inequality, $V(a)\ge V_{\rm cal}$ almost surely, with equality exactly on the event that $a$ is proportional to $u^*$. 
Hence, for a fixed mixture, the predictable direction attains the smallest width among deterministic directions.
For the uncalibrated direction $e_1$, $V(e_1)=\sigma_\Psi^2$.
\end{remark}

Under the conditions of Corollary~\ref{cor:stabilized-efficiency}, the variance $V_{\rm cal}$ in \eqref{eq:width} equals the semiparametric efficiency bound $V_{\rm eff}(b)$.
The calibration-span condition of Corollary~\ref{cor:stabilized-efficiency} holds, for example, when $q_{i-1}$ is consistent or when the features contain the limiting error.
Moreover, $V_{\rm eff}(b)$ is the bound for the limiting design with fixed behavior policy $b$, not an optimality result for the adaptive experiment or for confidence sequences.
In this sense, the width of MEL-OPE is governed by the same benchmark as the fixed-sample empirical likelihood estimator.

\section{Synthetic Studies}
\label{sec:synthetic}
\subsection{Data Generation Process}
We simulate episodes of length $H=1$, so that each episode consists of a single decision.
The state takes values in $\{-1,1\}$ and is uniformly distributed, and actions and rewards are binary. 
Given $(S_i,A_i)$, the reward is drawn with $\Pp(R_i=1\mid S_i,A_i)=\expit(-0.40+0.75S_i+0.85A_i+0.30S_iA_i)$. 
The target policy takes action $1$ with probability $\pi(1\mid S_i)=\expit(0.05+0.22S_i)$, and its value is $\theta_0=0.505$.
The behavior policy adapts to the rewards observed so far. Let $U_{i-1}\in[-1,1]$ be the average reward over the first $i-1$ episodes, rescaled from $[0,1]$, with $U_0=0$. 
In episode $i$, the behavior policy takes action $1$ with probability $b_i(1\mid S_i,\F_{i-1})=0.4+0.2\,\expit(-0.20+0.40S_i+2U_{i-1})$.

\subsection{Baselines}
We compare MEL-OPE with three betting-based baselines: Betting-IW and Betting-DR \citep{waudby2024anytime}, and Martingale Off-Policy Evaluation (MOPE) \citep{KarampatziakisEtAl2021}.
All three were developed for contextual bandits, and we adapt them to our episodic setting by treating each episode as one round.
All results are based on $500$ independent replications.
The implementation details are deferred to the Supplementary Material.

\subsection{Main Results}
\begin{figure*}[htbp]
\centering
\subfloat[Coverage]{%
    \includegraphics[width=0.35\textwidth]{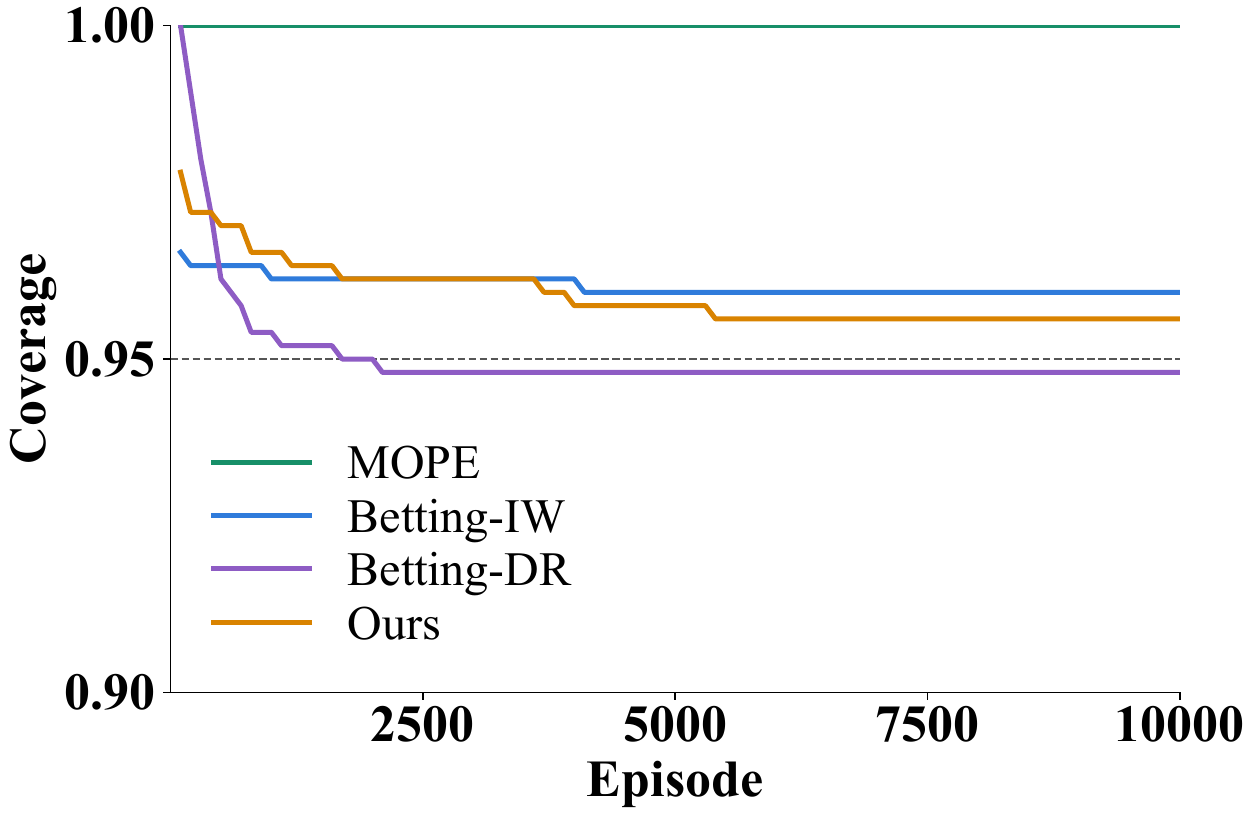}
}
\subfloat[Width]{%
    \includegraphics[width=0.35\textwidth]{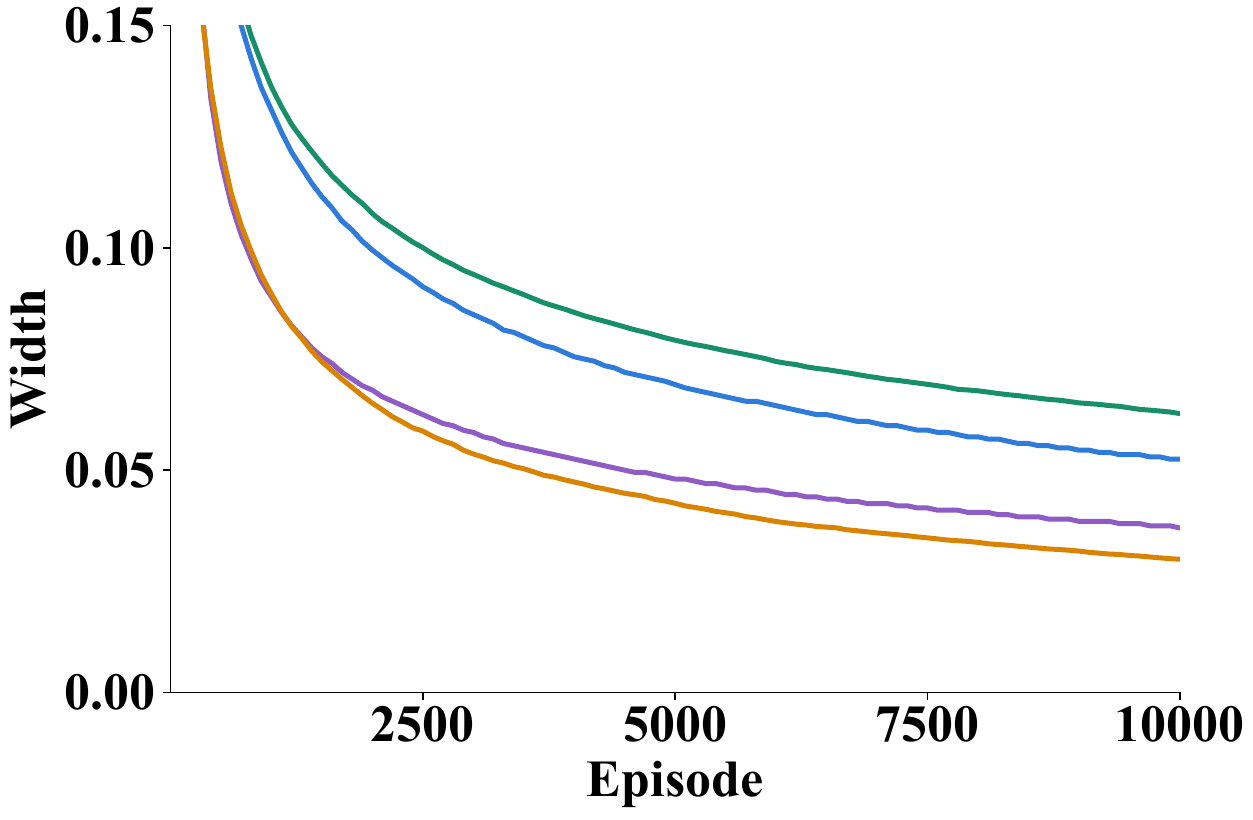}
}
\caption{Anytime-valid inference under adaptive logging}
\label{figure:1}
\end{figure*}

\textit{MEL-OPE Is Anytime-Valid and Narrows Faster.}
Figure~\ref{figure:1} shows the anytime coverage (left) and confidence-sequence width (right) over $10{,}000$ episodes.
The empirical anytime coverage of all methods remains within Monte Carlo error of the nominal $95\%$ level (dashed line) throughout the $10{,}000$ episodes.
The right panel shows that our method yields the narrowest confidence sequences, and the advantage grows as the target width decreases.
At widths of $0.06$, $0.05$ and $0.04$, our method needs $2{,}400$, $3{,}600$ and $5{,}700$ episodes, whereas Betting-DR needs $2{,}800$, $4{,}500$ and $8{,}200$, savings of $14.3\%$, $20.0\%$ and $30.5\%$.
Within $10{,}000$ episodes, Betting-IW reaches neither $0.05$ nor $0.04$, and MOPE reaches none of the three widths.
At $n=10{,}000$, the widths are $0.030$ for our method, $0.037$ for Betting-DR, $0.053$ for Betting-IW, and $0.063$ for MOPE.
Results for horizons $H\in\{2,3,4\}$ are reported in Figure~1 of the Supplementary Material.

\begin{figure*}[htbp]
\centering
\subfloat[Calibration]{%
    \includegraphics[width=0.32\textwidth]{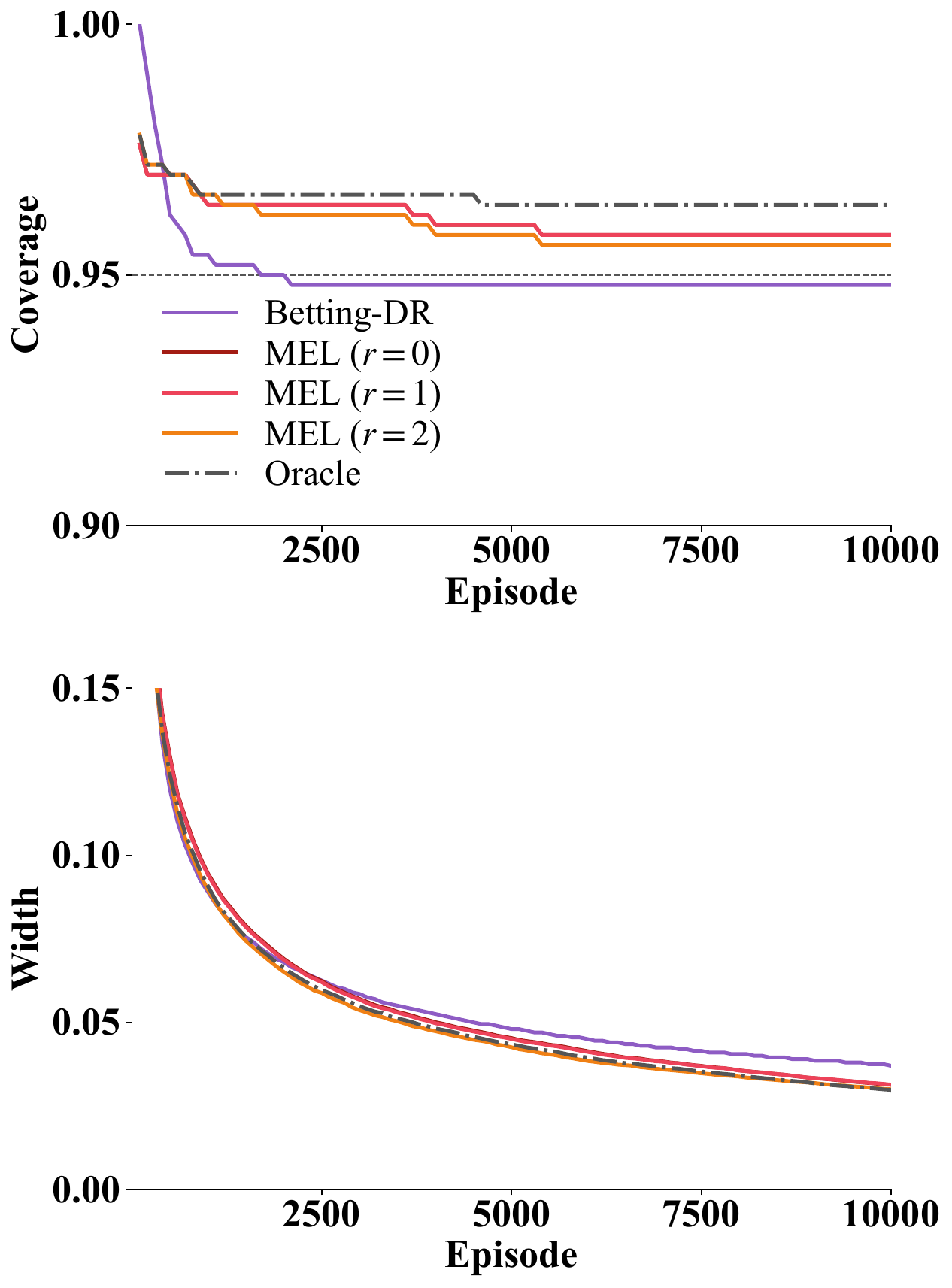}
    \label{figure:ablation-calibration}
}
\subfloat[Betting rule]{%
    \includegraphics[width=0.32\textwidth]{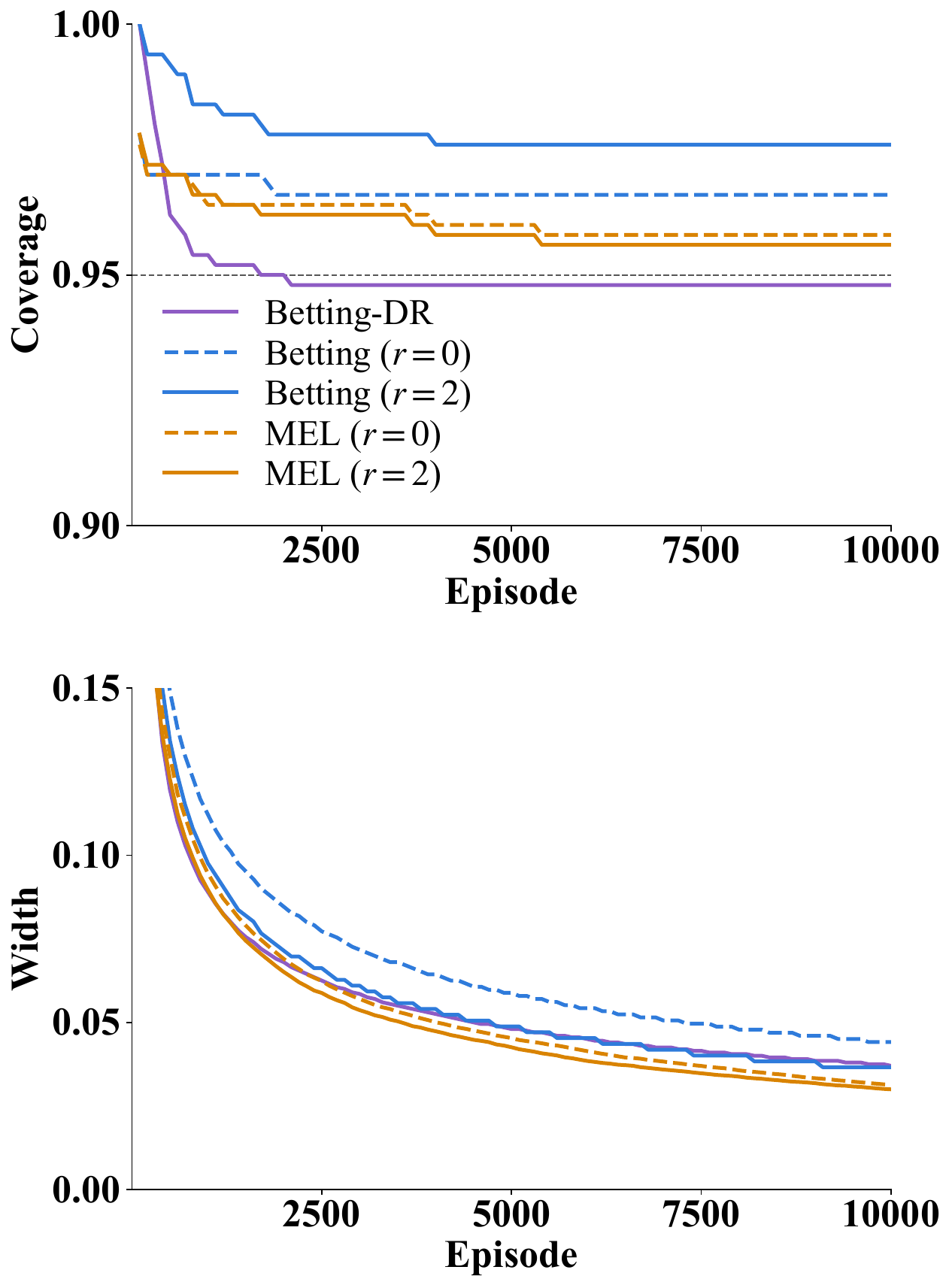}
    \label{figure:ablation-betting}
}
\subfloat[Predictable direction]{%
    \includegraphics[width=0.32\textwidth]{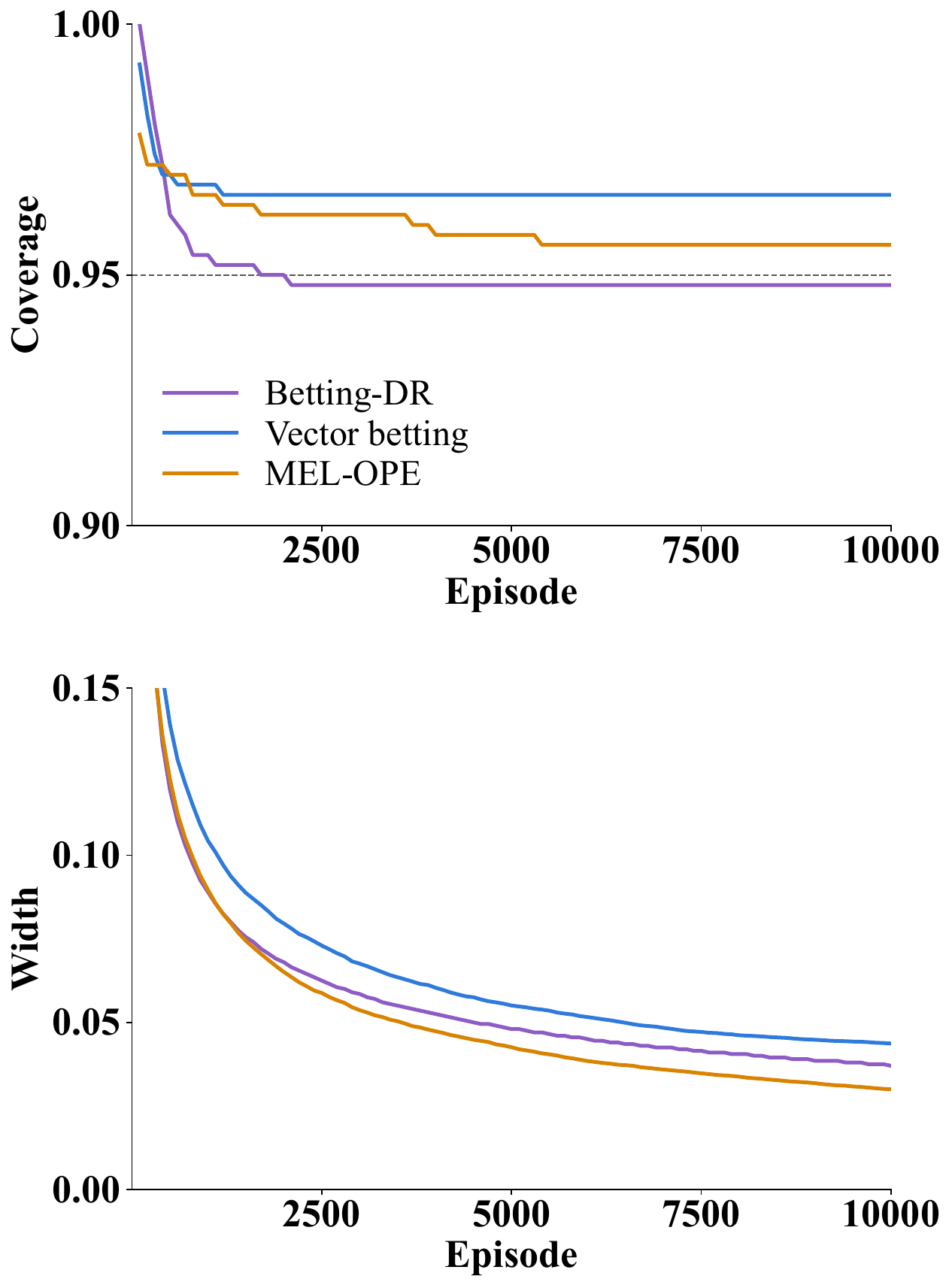}
    \label{figure:ablation-direction}
}
\caption{Ablation studies of MEL-OPE: (a) calibration; (b) betting rule; (c) predictable direction.}
\label{figure:ablation}
\end{figure*}

\textit{Ablation Study on Calibration Moments.}
We first isolate the calibration moments while holding the betting rule fixed, varying the number of calibration features $r$ and including as a benchmark the oracle that uses the true $Q^\pi$, whose width is governed by $V_{\rm or}$.
All variants maintain anytime coverage (Figure~\ref{figure:ablation-calibration}).
With $H=1$, calibration with $r=2$ reduces $\sigma_\Psi^2=0.262$ to $V_{\rm cal}=V_{\rm or}=0.240$, and the width at $n=10{,}000$ from $0.032$ to the oracle width $0.030$.
With $H=3$, calibration reduces the width from $0.066$ to $0.051$ (Supplementary Material).
Relative to the oracle with the same $r$, the width falls from $1.32$ to $1.19$ times the oracle width, in close agreement with the values $1.33$ and $1.15$ predicted by Proposition~\ref{prop:efficiency-decomposition}.

\textit{Ablation Study on Betting Rule.}
We next isolate the betting rule.
We compare MEL with the betting rule of \citet{WaudbySmithRamdas2024}, called Betting and made two-sided by a union bound, applied to the same scores as MEL: the doubly robust score $\Psi_i(q)$ and its calibrated version.
For the calibrated score, Betting subtracts a predictable control-variate term, whereas MEL calibrates through its learned direction.
Figure~\ref{figure:ablation-betting} shows that all procedures maintain anytime coverage close to or above the nominal level, and MEL is narrower than Betting at every episode for both scores.
At $n=10{,}000$, MEL reduces the width from $0.044$ to $0.031$ for the doubly robust score and from $0.037$ to $0.030$ for the calibrated score. Thus the betting rule of MEL improves efficiency on its own, regardless of the score.

\textit{Ablation Study on the Predictable Direction.}
Finally, we isolate the predictable direction $\widehat a_{i-1}(\theta)$ in \eqref{eq:scalar-score}.
We compare MEL-OPE with a vector-betting variant that mixes over all $r+1$ directions of the moment vector (Remark~\ref{rem:vector-eprocess}), using the same scores and calibration moments.
Figure~\ref{figure:ablation-direction} shows that both maintain anytime coverage.
At $n=10{,}000$, the vector variant has width $0.044$, about $1.5$ times that of MEL-OPE ($0.030$), below the asymptotic factor $\sqrt3\approx1.73$ because constant terms still matter at this $n$, and wider even than Betting-DR ($0.037$).
The bets must therefore concentrate on the learned direction, which approximates $u^*$ in \eqref{eq:efficient-profile-direction}.
Spreading them over all directions dilutes the evidence about $\theta_0$.

\begin{figure*}[htbp]
\centering
\subfloat[$q=0$]{%
    \includegraphics[width=0.24\textwidth]{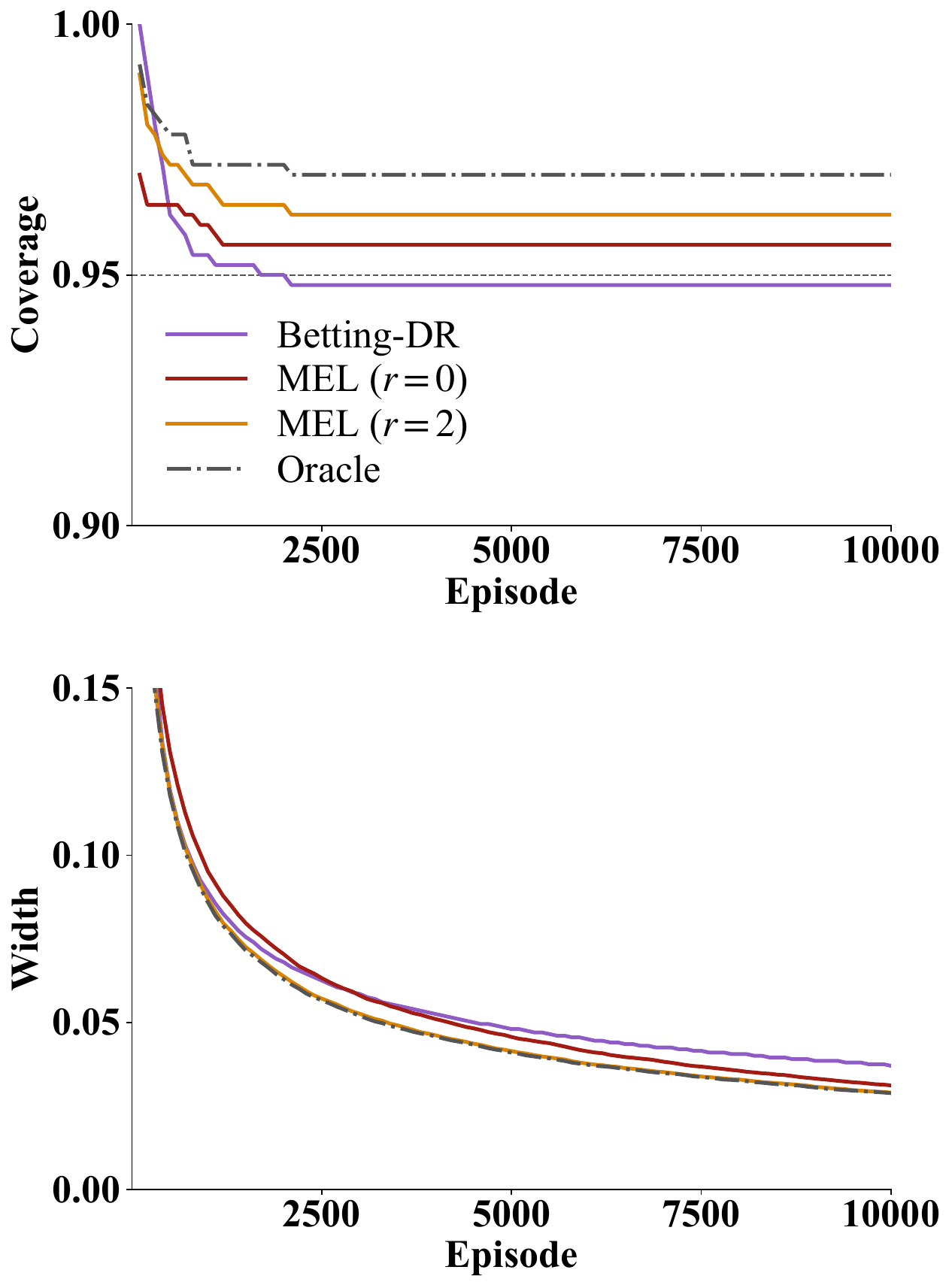}
}
\subfloat[Error partly in span]{%
    \includegraphics[width=0.24\textwidth]{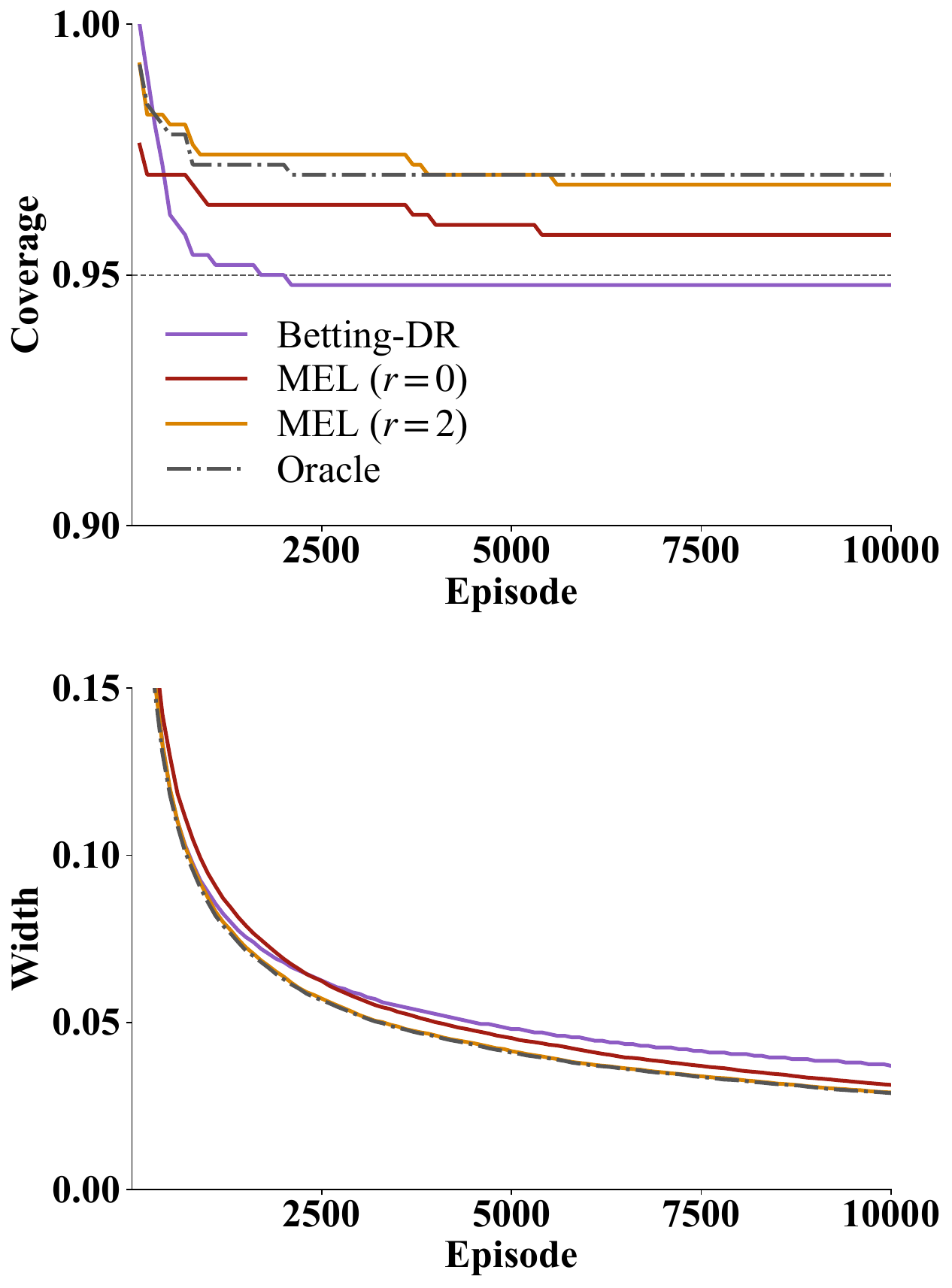}
}
\subfloat[Error in span]{%
    \includegraphics[width=0.24\textwidth]{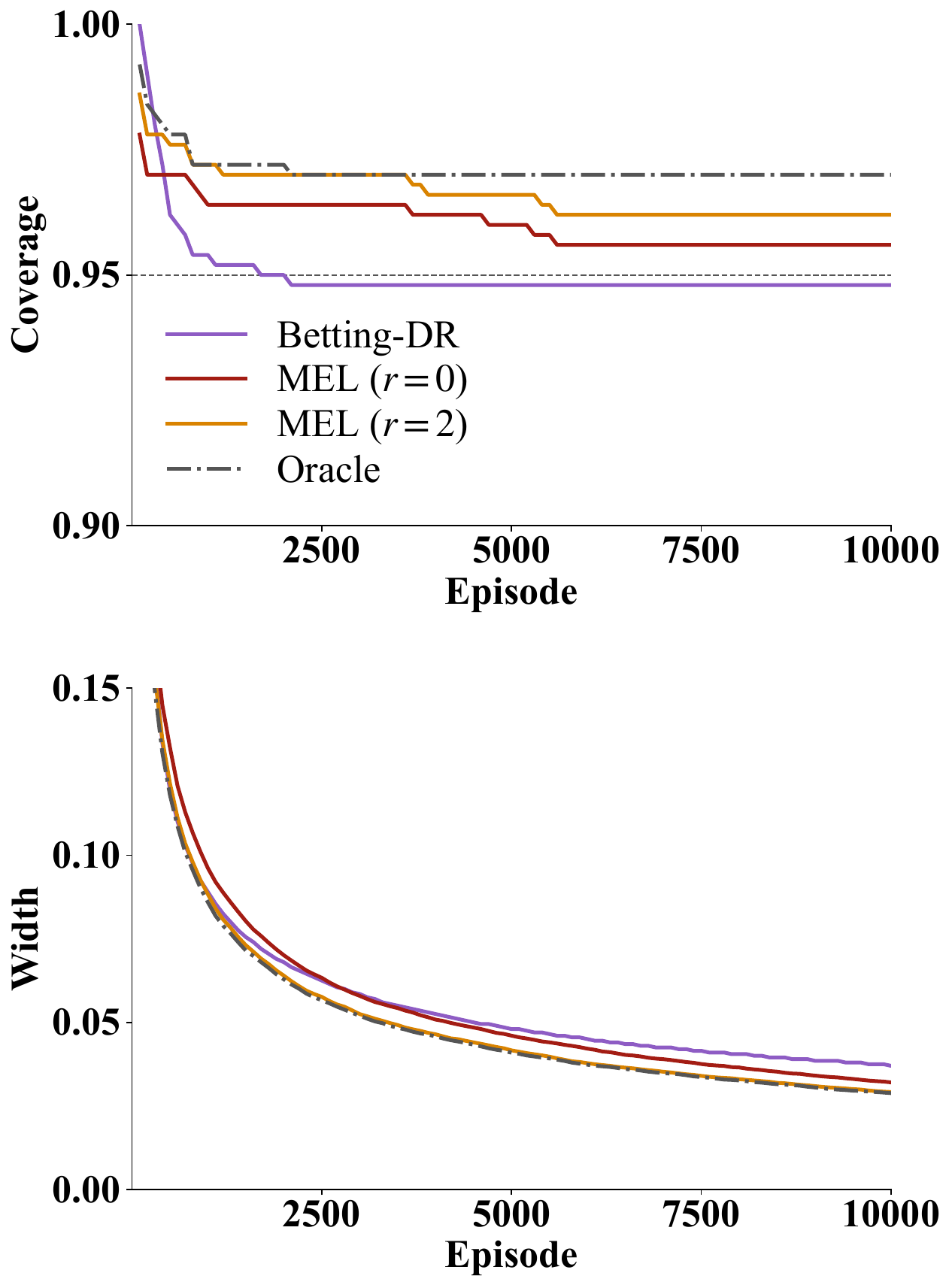}
}
\subfloat[$q=Q^\pi$]{%
    \includegraphics[width=0.24\textwidth]{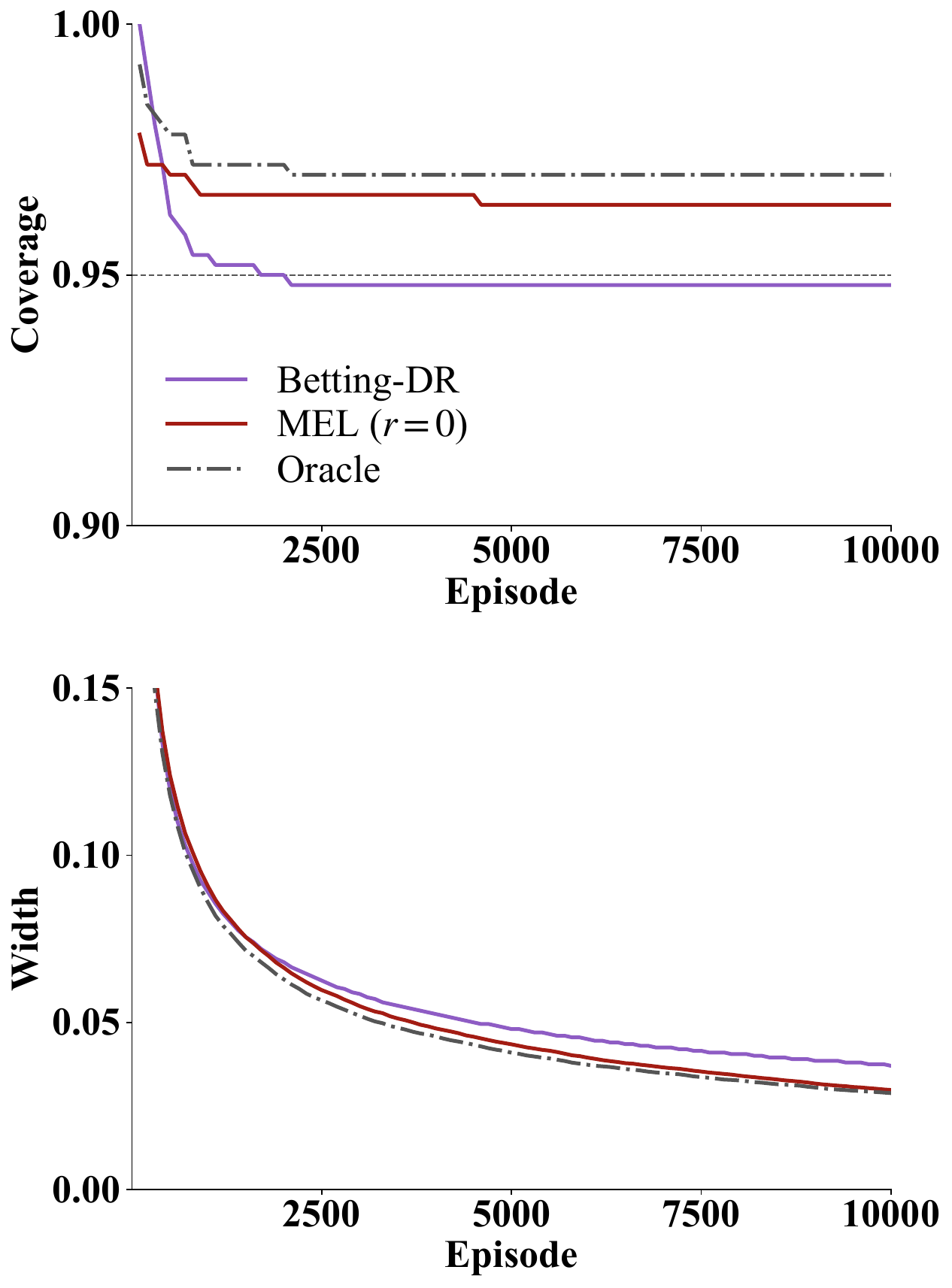}
}
\caption{Robustness to action-value errors. }
\label{figure:ablation-q}
\end{figure*}

\textit{Sensitivity to the Accuracy of $q$.}
We next vary the accuracy of $q$ while holding the betting rule fixed, setting (a) $q=0$, (b) $q=Q^\pi-u_1-u_2$, (c) $q=Q^\pi-u_1$ and (d) $q=Q^\pi$.
Figure~\ref{figure:ablation-q} shows that with $H=1$ calibration brings all four widths to the oracle width.
This is expected, since the calibration moments then capture every error.
Without calibration, the widths at $n=10{,}000$ range only from $0.030$ to $0.032$.
With $H=3$, where they capture $u_1$ but only half of $u_2$, calibration brings (a) and (c) to within $1\%$ of the oracle width, whereas (b) remains $19\%$ wider, close to the $15\%$ predicted by Proposition~\ref{prop:efficiency-decomposition} (Figure~3 of the Supplementary Material).

\textit{Comparison at Fixed Sample Sizes.} We also compare the methods at fixed sample sizes $n\in\{1{,}000,5{,}000,10{,}000\}$, adding the Wald interval based on the doubly robust score (Wald DR), the joint empirical likelihood interval without profiling (Joint EL), and the profile interval \eqref{eq:fixed-sample-CS} (Profile EL).
The results are reported in Table~1 of the Supplementary Material.
Profile EL attains the narrowest intervals with nominal coverage.
At $n=10{,}000$, it is $5.0\%$ narrower than Wald DR, reflecting the gain from calibration, and $26.9\%$ narrower than Joint EL, reflecting the gain from profiling.

\section{Real Data Application}
\label{sec:real}
\subsection{Application to LLM reasoning}
Large language models (LLMs) achieve strong performance through long chain-of-thought reasoning, but often overthink simple queries and incur substantial token costs \citep{srivastava-etal-2026-llms}.
This raises a practical question: \textit{does enabling thinking improve accuracy enough to justify its additional token consumption relative to non-thinking mode?}
We study this trade-off in single- and multi-turn conversation streams, where each turn is adaptively assigned to one mode with a known probability and only the outcome of the selected mode is observed.
For each outcome, we target $\Delta=V^{\pi_1}-V^{\pi_0}$, where $\pi_1$ enables thinking at every turn and $\pi_0$ disables it at every turn, and apply MEL-OPE to the corresponding contrast of doubly robust scores, as detailed in the Supplementary Material.
We evaluate this trade-off using Qwen3.5-9B \citep{qwen3.5} on MMLU \citep{hendrycks2021mmlu} and MuSiQue \citep{trivedi-etal-2022-musique}, which correspond to single-turn ($H=1$) and multi-turn ($H=2$) settings.
Further details are deferred to the Supplementary Material.

\begin{figure*}[htbp]
\centering
\subfloat[Accuracy gain]{%
    \includegraphics[width=0.9\textwidth]{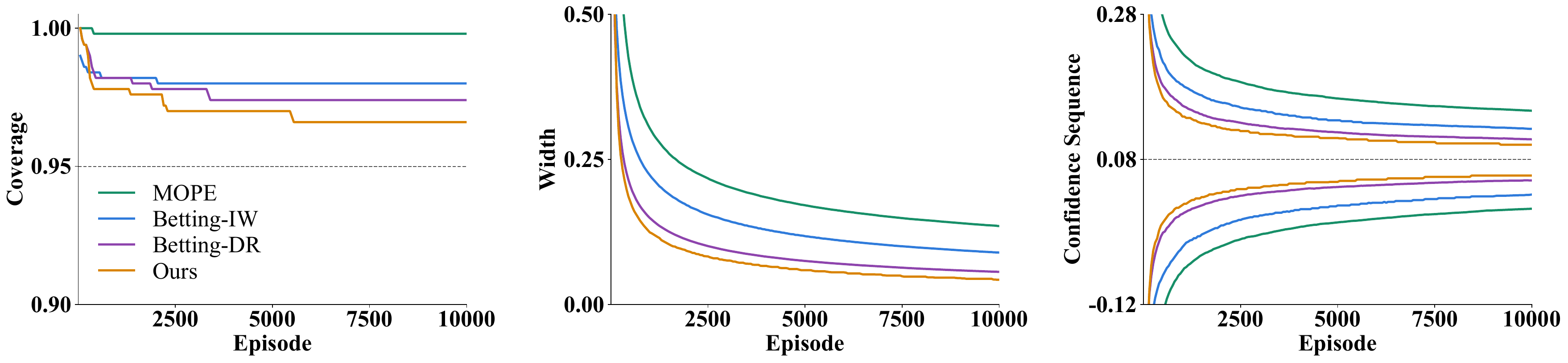}%
}

\subfloat[Additional output tokens]{%
    \includegraphics[width=0.9\textwidth]{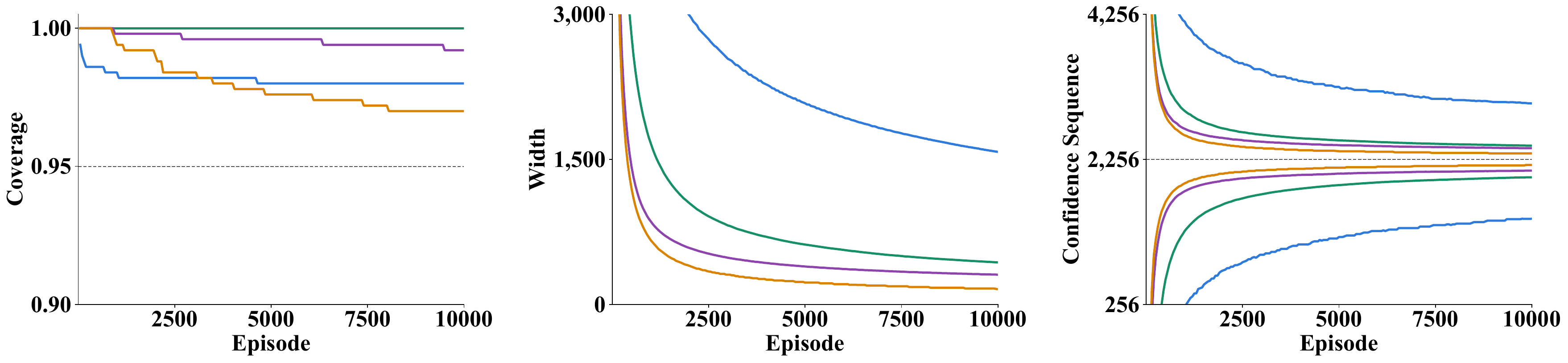}%
}
\caption{Anytime-valid inference for thinking versus non-thinking mode of Qwen3.5-9B on MMLU.}
\label{figure:mmlu}
\end{figure*}

Figure~\ref{figure:mmlu} reports anytime-valid off-policy inference for the accuracy gain and the additional output tokens of thinking over non-thinking mode on MMLU, and the corresponding results on MuSiQue are deferred to the Supplementary Material.
In both settings, all methods maintain anytime coverage above the nominal level of $0.95$ (left panels), and our method attains the smallest width at every episode (middle panels).
On MMLU, at the final episode ($n=10{,}000$) our method attains a width of $0.045$ for the accuracy gain, compared with $0.059$ for Betting-DR, $0.090$ for Betting-IW and $0.137$ for MOPE, i.e., intervals that are $23.7\%$, $50.0\%$ and $67.2\%$ narrower, respectively.
For the additional output tokens, the corresponding widths are $159$, $198$, $1{,}585$ and $408$, i.e., $19.7\%$, $90.0\%$ and $61.0\%$ narrower, respectively.
The right panel of Figure~\ref{figure:mmlu} shows that thinking improves accuracy by $5$ to $10$ percentage points at the cost of over $2{,}000$ additional output tokens per question, i.e., roughly $200$ to $400$ tokens per percentage point of accuracy.
On the multi-hop questions of MuSiQue, enabling thinking in both turns is considerably more expensive: exact-match accuracy rises by $4$ to $9$ percentage points, while each question consumes over $4{,}000$ additional output tokens.

\subsection{Application to Retrieval-Augmented Generation}
In this section, we compare two retrieval-augmented generation (RAG) strategies on HotpotQA \citep{yang2018hotpotqa} using Qwen3.5-9B \citep{qwen3.5}.
Standard RAG \citep{lewis2020rag} retrieves passages once for each question, whereas IRCoT \citep{trivedi-etal-2023-interleaving} interleaves retrieval with chain-of-thought reasoning, using each reasoning step to retrieve further passages.
Each question forms an episode with a single decision ($H=1$), in which it is assigned to one strategy with a known probability that adapts to earlier outcomes.
We use the same policy contrast for accuracy, with $\pi_1$ selecting IRCoT and $\pi_0$ selecting standard RAG.

\begin{figure*}[htbp]
\centering
\includegraphics[width=0.9\textwidth]{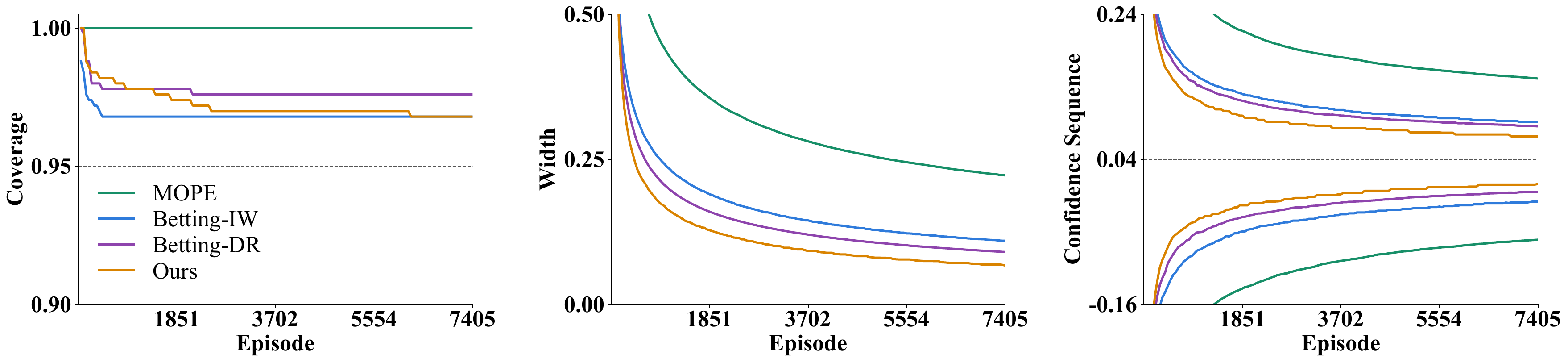}
\caption{Anytime-valid inference for the accuracy gain of IRCoT over standard RAG with Qwen3.5-9B on HotpotQA. }
\label{figure:hotpotqa}
\end{figure*}

Figure~\ref{figure:hotpotqa} shows that all methods maintain anytime coverage above the nominal level of $0.95$.
Our method again achieves the smallest width at every episode.
At the final episode ($n=7{,}405$), its width is $0.0675$, compared with $0.0910$ for Betting-DR, $0.1104$ for Betting-IW and $0.2234$ for MOPE, i.e., $25.8\%$, $38.9\%$ and $69.8\%$ narrower, respectively.
This precision matters because the true accuracy gain of IRCoT over standard RAG is only about $4$ percentage points, so a confidence sequence must be narrow to separate it from zero.
At the final episode, the confidence sequence of our method lies above zero, whereas those of all baselines still contain zero.
Only our method detects that IRCoT is more accurate.

\section{Conclusion}
\label{sec:conclusion}
In this paper, we have developed an anytime-valid and efficient method for off-policy evaluation of large language model configurations from adaptively collected deployment data, along with theoretical guarantees corroborated by numerical experiments and real-data applications.
Our method, which we call MEL-OPE, adapts empirical likelihood to sequential inference by betting on calibrated doubly robust scores along a learned direction.
We showed that the doubly robust scores and calibration moments form a martingale difference sequence under arbitrary adaptive logging.
The fitted action-value functions therefore need not be consistent, as their errors affect only the variance.
This structure allows empirical likelihood to be converted into a nonnegative martingale, which yields coverage guarantees that hold uniformly over time in finite samples.
Moreover, the learned betting direction selects the variance-minimizing combination of these moments, without a separate calibration step.
As a result, the width of MEL-OPE matches that of the optimally calibrated fixed-sample interval up to a $\sqrt{\log n}$ factor, and its variance equals the efficiency bound of the limiting behavior policy when the calibration features capture the action-value error.
Empirically, MEL-OPE produced the narrowest confidence sequences among competing anytime-valid methods in synthetic studies and in applications to LLM reasoning and retrieval-augmented generation.

Several directions merit further study: (1) applying our method to settings with extremely long horizons, such as multi-agent systems in which a single episode may involve hundreds of sequential decisions across interacting agents; (2) developing anytime-valid inference under evolving user populations and query distributions, to enable continual monitoring of deployed language models; and (3) adaptively designing the data-collection policy that allocates incoming queries to candidate configurations, so as to reach a target width with fewer episodes.

\clearpage
\appendix

\section*{Supplementary Material}
This supplement provides additional material for the main paper.
Section~\ref{app:proofs} contains the proofs of all theoretical results in the main paper, namely Propositions~1--5, Theorems~1--3 and Corollary~1.
Section~\ref{app:alg} presents the complete pseudocode of the proposed MEL-OPE procedure.
Section~\ref{app:experiments} describes the implementation details of the synthetic studies, the real-data applications and the baseline methods.
Section~\ref{app:results} reports additional experimental results.

\section{Proofs}
\label{app:proofs}

\begin{proof}[Proof of Proposition~1]
Let $\G_{i,t}=\sigma(\F_{i-1},\Hh_{i,t})$ and $\G_{i,t}^{+}=\sigma(\G_{i,t},A_{i,t})$ denote the information immediately before and after action $A_{i,t}$, respectively.
For a bounded $\F_{i-1}$-measurable function $g_{i-1,t}(h,a)$, write $\bar g_{i-1,t}(h)=\sum_a\pi_t(a\mid h)g_{i-1,t}(h,a)$ and let $\zeta_{i,t}(g) = \gamma^t W_{i,t-1}\bigl[  \rho_{i,t}g_{i-1,t}(\Hh_{i,t},A_{i,t})  -\bar g_{i-1,t}(\Hh_{i,t})\bigr]$ be the $t$th summand of $C_i(g)$.
Under Assumption~1, $0\le\rho_{i,t}\le K_\rho$, $0\le W_{i,t}\le K_\rho^{t+1}$ and $|Q_t^\pi|\le HK_R$.
Hence, if $\sup_{h,a}|g_{i-1,t}(h,a)|\le K_g$, then
\[
  |\zeta_{i,t}(g)|\le\gamma^tK_\rho^{t}(1+K_\rho)K_g,
\]
so every random variable below is bounded and all conditional expectations exist.

We first show that $\E[C_i(g)\mid\F_{i-1}]=0$ for every bounded $\F_{i-1}$-measurable $g$.
Conditional on $\G_{i,t}$, abbreviate the behavior and target action probabilities by $b_t(a)$ and $\pi_t(a)$, respectively.
By Assumption~1, $\pi_t(a)\le K_\rho b_t(a)$, so $\pi_t(a)=0$ whenever $b_t(a)=0$. Hence
\[
\E\!\left[\rho_{i,t}g_{i-1,t}(\Hh_{i,t},A_{i,t})\mid\G_{i,t}\right]=\sum_{a:b_t(a)>0}b_t(a)\frac{\pi_t(a)}{b_t(a)}g_{i-1,t}(\Hh_{i,t},a)= \bar g_{i-1,t}(\Hh_{i,t}).
\]
Since $W_{i,t-1}$ is $\G_{i,t}$-measurable and $\F_{i-1}\subseteq\G_{i,t}$, the tower property gives
\begin{align}
      \E[\zeta_{i,t}(g)\mid\G_{i,t}]&=0\quad(t=0,\ldots,H-1),\nonumber\\
  \E[C_i(g)\mid\F_{i-1}]&=\sum_{t=0}^{H-1}\E\bigl\{\E[\zeta_{i,t}(g)\mid\G_{i,t}]\mid\F_{i-1}\bigr\}=0.
  \label{eq:S-centering}\tag{S1}
\end{align}
The argument applies componentwise when $g$ is vector-valued.
In particular, $\E[C_i(f)\mid\F_{i-1}]=0$.

We next show that $\Psi_i(q)-\Psi_i(Q^\pi)=C_i(e)$ pathwise, where $e_{i-1,t}=Q_t^\pi-q_{i-1,t}$.
Since $\bar e_{i-1,t}=V_t^\pi-v_{i-1,t}$ and $\bar e_{i-1,H}=0$,
\begin{align}
  \Psi_i(q)-\Psi_i(Q^\pi)
  &=-\bar e_{i-1,0}(S_{i,0})+\sum_{t=0}^{H-1}\gamma^tW_{i,t}e_{i-1,t}(\Hh_{i,t},A_{i,t})
    -\sum_{t=0}^{H-1}\gamma^{t+1}W_{i,t}\bar e_{i-1,t+1}(\Hh_{i,t+1})\notag\\
  &=\sum_{t=0}^{H-1}\gamma^tW_{i,t-1}\bigl[\rho_{i,t}e_{i-1,t}(\Hh_{i,t},A_{i,t})-\bar e_{i-1,t}(\Hh_{i,t})\bigr]
   =C_i(e).\label{eq:S-pathwise}\tag{S2}
\end{align}
The first equality follows from (6), since $v_{i-1,t}-V_t^\pi=-\bar e_{i-1,t}$ and $q_{i-1,t}-Q_t^\pi=-e_{i-1,t}$.
For the second, we write $W_{i,t}=W_{i,t-1}\rho_{i,t}$ in the first sum.
In the last sum we substitute $t+1\mapsto t$ and drop the $t=H$ term because $\bar e_{i-1,H}=0$.
Finally, $-\bar e_{i-1,0}(S_{i,0})$ becomes the $t=0$ term because $W_{i,-1}=1$ and $\Hh_{i,0}=S_{i,0}$.

We now show that $\E[\phi_i^\pi\mid\F_{i-1}]=0$.
Define the oracle temporal-difference residual by $\varepsilon_{i,t}=R_{i,t} +\gamma V_{t+1}^{\pi}(\Hh_{i,t+1}) -Q_t^\pi(\Hh_{i,t},A_{i,t})$.
By the environment assumption in Section~2, for every Borel set $B$,
\[
  \Pp\{(R_{i,t},S_{i,t+1})\in B\mid\G_{i,t}^{+}\}=P_t(B\mid\Hh_{i,t},A_{i,t}),
\]
where the kernel $P_t$ is common to all $i$ and does not involve $\F_{i-1}$.
Since $\Hh_{i,t+1}=(\Hh_{i,t},A_{i,t},R_{i,t},S_{i,t+1})$, the Bellman equation
$Q_t^\pi(h,a)=\int\{r+\gamma V_{t+1}^\pi(h,a,r,s')\}\,P_t(dr,ds'\mid h,a)$ gives
\begin{equation}
  \E[\varepsilon_{i,t}\mid\G_{i,t}^{+}]=0.
  \label{eq:S-bellman}\tag{S3}
\end{equation}
Substituting $q=Q^\pi$, and hence $v=V^\pi$, into (6) yields
\begin{equation}
  \phi_i^\pi=\nu_i+\sum_{s=0}^{H-1}\chi_{i,s},
  \qquad
  \nu_i=V_0^\pi(S_{i,0})-\theta_0,
  \qquad
  \chi_{i,s}=\gamma^sW_{i,s}\varepsilon_{i,s}.
  \label{eq:S-oracle}\tag{S4}
\end{equation}
Since $W_{i,s}$ is $\G_{i,s}^{+}$-measurable, \eqref{eq:S-bellman} gives $\E[\chi_{i,s}\mid\G_{i,s}^{+}]=0$.
Moreover, $S_{i,0}\sim\mu_0$ is independent of $\F_{i-1}$, so $\E[\nu_i\mid\F_{i-1}]=0$.
Hence $\E[\phi_i^\pi\mid\F_{i-1}]=0$.

We next show that $\E[\phi_i^\pi C_i(f)^\top\mid\F_{i-1}]=0$.
By \eqref{eq:S-oracle} and $C_i(f)=\sum_{t}\zeta_{i,t}(f)$,
\[
  \E[\phi_i^\pi C_i(f)^\top\mid\F_{i-1}]
  =\sum_{t=0}^{H-1}\E[\nu_i\zeta_{i,t}(f)^\top\mid\F_{i-1}]
  +\sum_{t=0}^{H-1}\sum_{s=0}^{H-1}\E[\chi_{i,s}\zeta_{i,t}(f)^\top\mid\F_{i-1}].
\]
Every summand vanishes.
First, $\nu_i$ is $\G_{i,t}$-measurable, so by \eqref{eq:S-centering},
\[
  \E[\nu_i\zeta_{i,t}(f)^\top\mid\F_{i-1}]=\E\bigl\{\nu_i\,\E[\zeta_{i,t}(f)^\top\mid\G_{i,t}]\bigm|\F_{i-1}\bigr\}=0.
\]
If $s<t$, then $\chi_{i,s}$ is a function of $(\F_{i-1},\Hh_{i,t})$, hence $\G_{i,t}$-measurable, and the same argument applies.
If $s\ge t$, then $\zeta_{i,t}(f)$ and $W_{i,s}$ are $\G_{i,s}^{+}$-measurable, so by \eqref{eq:S-bellman},
\[
  \E[\chi_{i,s}\zeta_{i,t}(f)^\top\mid\F_{i-1}]
  =\E\bigl\{\gamma^sW_{i,s}\zeta_{i,t}(f)^\top\,\E[\varepsilon_{i,s}\mid\G_{i,s}^{+}]\bigm|\F_{i-1}\bigr\}=0.
\]

Finally, the error $e_{i-1,t}=Q_t^\pi-q_{i-1,t}$ is $\F_{i-1}$-measurable and bounded by $HK_R+K_q$.
Applying \eqref{eq:S-centering} with $g=e$ and using \eqref{eq:S-pathwise} gives
\[
  \E[\Psi_i(q)\mid\F_{i-1}]
  =
  \E[\Psi_i(Q^\pi)\mid\F_{i-1}]+\E[C_i(e)\mid\F_{i-1}]
  =\theta_0.
\]
Together with $\E[C_i(f)\mid\F_{i-1}]=0$, this proves $\E[G_i(\theta_0)\mid\F_{i-1}]=0$.
\end{proof}

\begin{proof}[Proof of Proposition~2]
By Proposition~1, $G_i(\theta_0)$ is a martingale difference with respect to $(\F_i)_{i\ge0}$.
Write $$Z_n=\frac{1}{\sqrt n}\sum_{i=1}^nG_i(\theta_0) =\begin{pmatrix}Z_{\Psi,n}\\Z_{C,n}\end{pmatrix}, \qquad \Omega=\begin{pmatrix}\sigma_\Psi^2 & \xi^\top\\\xi & \Omega_C\end{pmatrix}.$$
Fix $u\in\R^{r+1}$ and let $d_{n,i}=n^{-1/2}u^\top G_i(\theta_0)$, so that $|d_{n,i}|\le n^{-1/2}\|u\|K_G$.
Then the conditional Lindeberg condition and the conditional variance condition hold:
\begin{gather*}
  \sum_{i=1}^n\E\bigl[d_{n,i}^2\one\{|d_{n,i}|>\epsilon\}\mid\F_{i-1}\bigr]=0
  \quad\text{for every }\epsilon>0\text{ and } n>\|u\|^2K_G^2/\epsilon^2,\\
  \sum_{i=1}^n\E[d_{n,i}^2\mid\F_{i-1}]
  =u^\top\Bigl\{\frac1n\sum_{i=1}^n\E[G_i(\theta_0)G_i(\theta_0)^\top\mid\F_{i-1}]\Bigr\}u
  \xrightarrow{p}u^\top\Omega u,
\end{gather*}
where the convergence follows from Assumption~2.
Moreover, the $\sigma$-fields $\F_{n,i}:=\F_i$ satisfy the nesting condition $\F_{n,i}\subseteq\F_{n+1,i}$, which is needed because the limit $\Omega$ may be random.
Theorem~3.2 and Corollary~3.1 of \citet{HallHeyde1980} therefore give $\E\{\exp(\mathrm i\,u^\top Z_n)\one_F\}\to\E\{\exp(-\tfrac12u^\top\Omega u)\one_F\}$ for every $F\in\F_\infty$. As $u$ is arbitrary,
\begin{equation}
  Z_n\xrightarrow{d\text{-st}}\Omega^{1/2}N,
  \label{eq:S-clt}\tag{S5}
\end{equation}
where $N\sim N(0,I_{r+1})$ is independent of $\F_\infty$. 
In particular, $(Z_n,\Omega)\xrightarrow{d}(\Omega^{1/2}N,\Omega)$.
Let $\Xi_i=G_i(\theta_0)G_i(\theta_0)^\top-\E[G_i(\theta_0)G_i(\theta_0)^\top\mid\F_{i-1}]$.
Each entry satisfies $\E[(\Xi_i)_{jk}\mid\F_{i-1}]=0$ and $|(\Xi_i)_{jk}|\le2K_G^2$, so by the orthogonality of martingale differences,
\[
  \E\Bigl[\Bigl\{\frac1n\sum_{i=1}^n(\Xi_i)_{jk}\Bigr\}^2\Bigr]
  =\frac1{n^2}\sum_{i=1}^n\E\bigl[(\Xi_i)_{jk}^2\bigr]
  \le\frac{4K_G^4}{n}\to0.
\]
By Chebyshev's inequality, $n^{-1}\sum_{i=1}^n\Xi_i\xrightarrow{p}0$.
As the dimension is fixed, Assumption~2 then gives
\begin{equation}
  \frac1n\sum_{i=1}^nG_i(\theta_0)G_i(\theta_0)^\top
  \xrightarrow{p}\Omega.
  \label{eq:S-second-moment}\tag{S6}
\end{equation}
In particular, $n^{-1}\sum_i C_i(f)C_i(f)^\top\xrightarrow{p}\Omega_C$, where $\Omega_C$ is positive definite because it is a principal submatrix of $\Omega$.

We first derive the empirical likelihood expansion for $X_i=G_i(\theta_0)$ and $X_i=C_i(f)$.
For either choice, let $\bar X_n=\frac1n\sum_{i=1}^n X_i$ and $S_{X,n}=\frac1n\sum_{i=1}^n X_iX_i^\top,$ and let $\mathcal R_{X,n}$ be the empirical likelihood ratio under the constraint $\sum_i p_iX_i=0$.
In both cases, $\|\bar X_n\|=O_p(n^{-1/2})$, $S_{X,n}$ converges in probability to a positive definite matrix, and $\|X_i\|\le K_G$.

If zero is outside the interior of the convex hull of $X_1,\ldots,X_n$, a separating hyperplane gives a unit vector $u$ such that $u^\top X_i\ge0$ for every $i$.
Since $(u^\top X_i)^2\le K_G u^\top X_i$, it follows that
\[
  \lambda_{\min}(S_{X,n})\le u^\top S_{X,n}u\le K_G u^\top\bar X_n\le K_G\|\bar X_n\|.
\]
The left-hand side is bounded away from zero with probability tending to one, while the right-hand side converges to zero in probability.
Thus zero lies in the interior of the convex hull with probability tending to one.

On this event, the maximizing weights have the form $p_i=\{n(1+\lambda^\top X_i)\}^{-1}$, where $\lambda$ solves $\frac1n\sum_{i=1}^n\frac{X_i}{1+\lambda^\top X_i}=0.$
If $\lambda\ne0$, set $u=\lambda/\|\lambda\|$. Taking the inner
product of the multiplier equation with $u$ gives
\[
  u^\top\bar X_n=\|\lambda\|\frac1n\sum_{i=1}^n\frac{(u^\top X_i)^2}{1+\lambda^\top X_i}\ge\frac{\|\lambda\|\lambda_{\min}(S_{X,n})} {1+K_G\|\lambda\|}.
\]
Consequently,
\[
\|\lambda\|\bigl\{\lambda_{\min}(S_{X,n})-K_G\|\bar X_n\|\bigr\}\le \|\bar X_n\|,
\]
so $\|\lambda\|=O_p(n^{-1/2})$.

Let
\[
  \mathcal E_{X,n}=\bigl\{0\in\operatorname{int}\operatorname{conv}(X_1,\ldots,X_n)\bigr\}\cap\bigl\{K_G\|\lambda\|<1\bigr\},
\]
so that $\Pp(\mathcal E_{X,n})\to1$ by the two preceding displays.
On $\mathcal E_{X,n}$, the multiplier equation can be written as
\[
  0=\bar X_n-S_{X,n}\lambda+\frac1n\sum_{i=1}^n\frac{X_i(\lambda^\top X_i)^2}{1+\lambda^\top X_i},
  \qquad
  \Bigl\|\frac1n\sum_{i=1}^n\frac{X_i(\lambda^\top X_i)^2}{1+\lambda^\top X_i}\Bigr\|
  \le\frac{K_G^3\|\lambda\|^2}{1-K_G\|\lambda\|}=O_p(n^{-1}).
\]
Hence $\lambda=S_{X,n}^{-1}\bar X_n+O_p(n^{-1})$.
Expanding the log empirical likelihood gives
\begin{equation}
  -2\log\mathcal R_{X,n}
  =2n\lambda^\top\bar X_n-n\lambda^\top S_{X,n}\lambda+O_p(n\|\lambda\|^3)
  =n\bar X_n^\top S_{X,n}^{-1}\bar X_n+o_p(1).
  \label{eq:S-EL-expansion}\tag{S7}
\end{equation}
Let $\mathcal R_{C,n}=\max\{\prod_{i=1}^n(np_i):p\in\mathcal P_{C,n}\}$ denote the empirical likelihood ratio under the calibration constraint alone, where
\begin{align}
      \Delta_n&=\Bigl\{p\in[0,1]^n:\sum_{i=1}^np_i=1\Bigr\}, \nonumber\\
  \mathcal P_{C,n}&=\Bigl\{p\in\Delta_n:\sum_{i=1}^np_iC_i(f)=0\Bigr\},\nonumber\\
  \mathcal P_n(\theta)&=\Bigl\{p\in\Delta_n:\sum_{i=1}^np_iG_i(\theta)=0\Bigr\}.\nonumber
\end{align}
Applying \eqref{eq:S-EL-expansion} with $X_i=G_i(\theta_0)$ and $X_i=C_i(f)$, respectively, yields
\begin{align*}
  -2\log\mathcal R_n(\theta_0)
  &=Z_n^\top\Omega^{-1}Z_n+o_p(1),\\
  -2\log\mathcal R_{C,n}
  &=Z_{C,n}^\top\Omega_C^{-1}Z_{C,n}+o_p(1).
\end{align*}

Let $\widetilde p_1,\ldots,\widetilde p_n$ be the maximizing weights for $\mathcal R_{C,n}$ and set $\widetilde\theta_n=\sum_{i=1}^n\widetilde p_i\Psi_i(q).$
The multiplier bound gives $\max_i|n\widetilde p_i-1|=O_p(n^{-1/2})$.
Since $\Psi_i(q)-\theta_0$ is uniformly bounded and its sample mean is $O_p(n^{-1/2})$, we obtain $\widetilde\theta_n-\theta_0=O_p(n^{-1/2})$.
In particular, $\widetilde\theta_n\in\Theta$ with probability tending to one because $\theta_0$ is an interior point.
Let
\[
  \mathcal E_n=\mathcal E_{G,n}\cap\mathcal E_{C,n}\cap\{\widetilde\theta_n\in\Theta\},
\]
where $\mathcal E_{G,n}$ and $\mathcal E_{C,n}$ are the events $\mathcal E_{X,n}$ with $X_i=G_i(\theta_0)$ and $X_i=C_i(f)$, respectively; then $\Pp(\mathcal E_n)\to1$.

Since $G_i(\theta)=(\Psi_i(q)-\theta,\,C_i(f)^\top)^\top$,
\begin{align}
      \mathcal P_n(\theta)&=\mathcal P_{C,n}\cap\Bigl\{p:\sum_{i=1}^np_i\Psi_i(q)=\theta\Bigr\}\subseteq\mathcal P_{C,n},\nonumber\\
  \mathcal R_n(\theta)&=\max_{p\in\mathcal P_n(\theta)}\prod_{i=1}^n(np_i)\le\max_{p\in\mathcal P_{C,n}}\prod_{i=1}^n(np_i)\nonumber\\&=\mathcal R_{C,n} \nonumber
\end{align}
for every $\theta\in\Theta$.
Since $\widetilde p\in\mathcal P_{C,n}$ and $\sum_i\widetilde p_i\Psi_i(q)=\widetilde\theta_n$, we have $\widetilde p\in\mathcal P_n(\widetilde\theta_n)$.
Hence, on $\mathcal E_n$,
\[
  \mathcal R_n(\widehat\theta_{\rm EL})=\mathcal R_n(\widetilde\theta_n)=\mathcal R_{C,n}.
\]

On $\mathcal E_n$, we also have $\mathcal R_{C,n}>0$.
Since $p\mapsto\sum_{i=1}^n\log(np_i)$ is strictly concave on the convex set $\mathcal P_{C,n}\cap(0,1)^n$, the maximizer $\widetilde p$ is unique.
If $\theta'\in\Theta$ maximizes $\mathcal R_n(\theta)$, its maximizing weights $p'\in\mathcal P_n(\theta')\subseteq\mathcal P_{C,n}$ attain $\mathcal R_{C,n}$, and therefore $p'=\widetilde p$.
Then $\theta'=\sum_ip'_i\Psi_i(q)=\sum_i\widetilde p_i\Psi_i(q)=\widetilde\theta_n$.
Thus $\widehat\theta_{\rm EL}=\widetilde\theta_n$ is the unique maximizer on $\mathcal E_n$.
Define $V_{\rm cal}=\sigma_\Psi^2-\xi^\top\Omega_C^{-1}\xi>0$.
The block inverse formula gives
\[
  Z_n^\top\Omega^{-1}Z_n=\frac{(Z_{\Psi,n}-\xi^\top\Omega_C^{-1}Z_{C,n})^2} {V_{\rm cal}} +Z_{C,n}^\top\Omega_C^{-1}Z_{C,n}.
\]
Combining this identity with the two empirical likelihood expansions and the profile identity yields
\begin{align}
  -2\log\frac{\mathcal R_n(\theta_0)}{\mathcal R_n(\widehat\theta_{\rm EL})}
  &=-2\log\mathcal R_n(\theta_0)+2\log\mathcal R_{C,n}
   =\frac{(Z_{\Psi,n}-\xi^\top\Omega_C^{-1}Z_{C,n})^2}{V_{\rm cal}}+o_p(1),
  \label{eq:S-profile}\tag{S8}\\
  -2\log\mathcal R_n(\widehat\theta_{\rm EL})
  &=Z_{C,n}^\top\Omega_C^{-1}Z_{C,n}+o_p(1).\notag
\end{align}

By the joint convergence $(Z_n,\Omega)\xrightarrow{d}(\Omega^{1/2}N,\Omega)$ and the continuous mapping theorem, the two leading terms converge jointly to $(v^\top N)^2$ and $\|N\|^2-(v^\top N)^2$, where $v=\Omega^{-1/2}e_1/\|\Omega^{-1/2}e_1\|$ is $\F_\infty$-measurable.
Conditional on $\Omega$, these are the squared lengths of the projections of a standard Gaussian vector onto $\operatorname{span}(v)$ and its orthogonal complement, hence independent $\chi^2_1$ and $\chi^2_r$ variables. 
Since these conditional laws do not depend on $\Omega$, the same holds unconditionally. 
Likewise, $Z_n^\top\Omega^{-1}Z_n\xrightarrow{d}\|N\|^2\sim\chi^2_{r+1}$. This proves (20).
\end{proof}

\begin{proof}[Proof of Theorem~1]
For each fixed $\theta\in\Theta$, under $H_\theta:\theta_0=\theta$, Proposition~1 gives $\E[G_i(\theta)\mid\F_{i-1}]=0$.
Since $\widehat a_{i-1}(\theta)$ is $\F_{i-1}$-measurable,
\[
  \E[L_i(\theta)\mid\F_{i-1}]=\widehat a_{i-1}(\theta)^\top\E[G_i(\theta)\mid\F_{i-1}]=0.
\]
The bounds on $\widehat a_{i-1}(\theta)$ and $G_i(\theta)$ give $|L_i(\theta)|\le K_aK_G=K_L$.
Thus, for every $\beta\in\mathcal B=[-\eta/K_L,\eta/K_L]$,
\[
  1-\eta\le 1+\beta L_i(\theta)\le 1+\eta.
\]
It follows that $M_n(\theta,\beta)$ is nonnegative, $\F_n$-measurable, and bounded by $(1+\eta)^n$, hence integrable.
Using the recursion in (13), we obtain
\begin{align*}
  \E[M_n(\theta,\beta)\mid\F_{n-1}]
  &=M_{n-1}(\theta,\beta)\E[1+\beta L_n(\theta)\mid\F_{n-1}]\\
  &=M_{n-1}(\theta,\beta).
\end{align*}
Thus $\{M_n(\theta,\beta)\}_{n\ge0}$ is a nonnegative martingale with initial value one.

For fixed $\theta$, $M_n(\theta,\beta)$ is a polynomial in $\beta$ with $\F_n$-measurable coefficients, so it is jointly measurable in $(\beta,\omega)$.
Since $\varpi$ is a fixed probability measure on $\mathcal B$ and $M_n(\theta,\beta)$ is nonnegative, conditional Tonelli's theorem gives
\begin{align*}
  \E[E_n(\theta)\mid\F_{n-1}]
  &=\int_{\mathcal B} \E[M_n(\theta,\beta)\mid\F_{n-1}]\,\varpi(d\beta)\\
  &=\int_{\mathcal B}M_{n-1}(\theta,\beta)\,\varpi(d\beta)\\
  &=E_{n-1}(\theta).
\end{align*}
Hence $\{E_n(\theta)\}_{n\ge0}$ is also a nonnegative martingale with $E_0(\theta)=1$.
Applying Ville's inequality
\citep{Ville1939,HowardEtAl2021} yields
\[
  \Pp_\theta\!\left\{\sup_{n\ge1}E_n(\theta)\ge\alpha^{-1}\right\}\le\alpha,
\]
which proves (22).

Set $\mathcal C_0=\Theta$, consistent with $E_0(\theta)=1<\alpha^{-1}$, and let
$\mathcal A=\{\theta_0\in\mathcal C_n\text{ for all }n\ge0\}$ be the simultaneous coverage event.
By the definition of $\mathcal C_n$ in (15),
\[
  \mathcal A^{c}=\{\exists\,n\ge1:E_n(\theta_0)\ge\alpha^{-1}\}
  \subseteq\Bigl\{\sup_{n\ge1}E_n(\theta_0)\ge\alpha^{-1}\Bigr\},
\]
so (22) at $\theta=\theta_0$ gives $\Pp(\mathcal A)\ge1-\alpha$.
For any random time $T$ taking values in $\{0,1,\ldots\}\cup\{\infty\}$, $\mathcal A\cap\{T<\infty\}\subseteq\{\theta_0\in\mathcal C_T\}$.
In particular, for every almost surely finite stopping time $\tau$,
\[
  \Pp\{\theta_0\in\mathcal C_\tau\}\ge\Pp(\mathcal A\cap\{\tau<\infty\})=\Pp(\mathcal A)\ge1-\alpha. \qedhere
\]
\end{proof}

\begin{proof}[Proof of Proposition~3]
Fix $c\in\R^r$ and define the scalar function $g_{i-1,t}=e_{i-1,t}-c^\top f_{i-1,t}$, which is $\F_{i-1}$-measurable with $|g_{i-1,t}|\le HK_R+K_q+\|c\|K_f$.
Applying the orthogonality argument in the proof of Proposition~1 with $g$ in place of $f$ gives
\[
  \E\bigl[\phi_i^\pi C_i(e-c^\top f)\mid\F_{i-1}\bigr]=0.
\]
Squaring both sides of (23) and taking conditional expectations given $\F_{i-1}$ therefore eliminates the cross term and yields (24).

Under Assumption~2, let $a_c=(1,-c^\top)^\top$, so that by (8),
$a_c^\top G_i(\theta_0)=\Psi_i(q)-\theta_0-c^\top C_i(f)$.
Since $\E[a_c^\top G_i(\theta_0)\mid\F_{i-1}]=0$ by Proposition~1,
\[
  \Var\{a_c^\top G_i(\theta_0)\mid\F_{i-1}\}=\E\bigl[\{a_c^\top G_i(\theta_0)\}^2\mid\F_{i-1}\bigr],
\]
and Assumption~2 gives
\[
\frac1n\sum_{i=1}^n\E\bigl[(a_c^\top G_i(\theta_0))^2\mid\F_{i-1}\bigr]\xrightarrow{p}a_c^\top\Omega a_c =\sigma_\Psi^2-2c^\top\xi+c^\top\Omega_Cc.
\]

Averaging (24) over $i$ and using the convergence of the average oracle variance in Assumption~2 yields
\[
\frac1n\sum_{i=1}^n\E\bigl[C_i(e-c^\top f)^2\mid\F_{i-1}\bigr]\xrightarrow{p} a_c^\top\Omega a_c-V_{\rm or}.
\]
Thus $\Gamma(c)$ exists, and the limiting average conditional variance of the calibrated score is $V_{\rm or}+\Gamma(c)$.

Since $\Omega_C$ is a principal submatrix of the positive definite matrix $\Omega$, it is positive definite.
With $c^*=\Omega_C^{-1}\xi$, completing the square gives
\[
V_{\rm or}+\Gamma(c)=a_c^\top\Omega a_c= V_{\rm cal}+(c-c^*)^\top\Omega_C(c-c^*),
\]
where $V_{\rm cal}=\sigma_\Psi^2-\xi^\top\Omega_C^{-1}\xi$.
Hence $c^*$ uniquely minimizes $\Gamma(c)$ and $V_{\rm cal}=V_{\rm or}+\Gamma(c^*)$.

Since each average defining $\Gamma(c)$ is nonnegative, $\Gamma(c)\ge0$.
Comparing $c^*$ with $c=0$ gives
\[
V_{\rm or} \le V_{\rm cal} \le V_{\rm or}+\Gamma(0) =\sigma_\Psi^2.
\]
Moreover, $V_{\rm cal}=V_{\rm or}$ if and only if $\Gamma(c^*)=0$.
\end{proof}

\begin{proof}[Proof of Proposition~4]
Write $D_i=\Psi_i(q)-\theta_0$, $\bar D_n=n^{-1}\sum_iD_i$, $C_i=C_i(f)$, $\bar C_n=n^{-1}\sum_iC_i$, and let $\lambda$ be the multiplier of $\mathcal R_{C,n}$, that is, the solution of $n^{-1}\sum_{i=1}^nC_i/(1+\lambda^\top C_i)=0$.
On the event $\mathcal E_n$ of the proof of Proposition~2, whose probability tends to one, $\widehat\theta_{\rm EL}=\widetilde\theta_n=\sum_i\widetilde p_i\Psi_i(q)$ with $n\widetilde p_i=(1+\lambda^\top C_i)^{-1}$, $\|\lambda\|=O_p(n^{-1/2})$, and $\lambda=S_{C,n}^{-1}\bar C_n+O_p(n^{-1})$, where $S_{C,n}=n^{-1}\sum_iC_iC_i^\top\xrightarrow{p}\Omega_C$.

Since $\sum_i\widetilde p_i=1$,
\[
  \widehat\theta_{\rm EL}-\theta_0=\sum_{i=1}^n\widetilde p_iD_i.
\]
On the event $\{K_G\|\lambda\|<1\}$, we have $n\widetilde p_i=1-\lambda^\top C_i+\epsilon_i$ with $|\epsilon_i|\le(\lambda^\top C_i)^2/(1-K_G\|\lambda\|)=O_p(n^{-1})$ uniformly in $i$.
As $|D_i|\le K_G$, it follows that
\[
  \widehat\theta_{\rm EL}-\theta_0
  =\bar D_n-\lambda^\top\frac1n\sum_{i=1}^nC_iD_i+O_p(n^{-1}).
\]
The off-diagonal block of \eqref{eq:S-second-moment} gives $n^{-1}\sum_iC_iD_i\xrightarrow{p}\xi$.
Together with $\lambda=\Omega_C^{-1}\bar C_n+o_p(n^{-1/2})$, this yields
\[
  \widehat\theta_{\rm EL}-\theta_0
  =\bar D_n-\xi^\top\Omega_C^{-1}\bar C_n+o_p(n^{-1/2})
  =\bar D_n-(c^*)^\top\bar C_n+o_p(n^{-1/2}).
\]
Multiplying by $\sqrt n$ proves (26).
With $a_{c^*}=(1,-(c^*)^\top)^\top$, the leading term equals $a_{c^*}^\top Z_n$. 
Since $a_{c^*}$ is $\F_\infty$-measurable and $Z_n\xrightarrow{d\text{-st}}\Omega^{1/2}N$, we have $a_{c^*}^\top Z_n\xrightarrow{d\text{-st}}(a_{c^*}^\top\Omega a_{c^*})^{1/2}N_1$ with $N_1\sim N(0,1)$ independent of $\F_\infty$.
The proof of Proposition~3 shows that $a_{c^*}^\top\Omega a_{c^*}=V_{\rm cal}$.
\end{proof}

\begin{proof}[Proof of Corollary~1]
Let $\sigma_t^2(h,a)$ denote the conditional variance of $R_t+\gamma V_{t+1}^\pi(\Hh_{t+1})$ given $(\Hh_t,A_t)=(h,a)$.
With the decomposition \eqref{eq:S-oracle}, for $s<t$ both $\nu_i$ and $\chi_{i,s}$ are $\G_{i,t}^{+}$-measurable, so by \eqref{eq:S-bellman},
\[
  \E[\nu_i\chi_{i,t}\mid\F_{i-1}]=\E[\chi_{i,s}\chi_{i,t}\mid\F_{i-1}]=0 .
\]
Moreover, since $S_{i,0}\sim\mu_0$ is independent of $\F_{i-1}$, $\E[\nu_i^2\mid\F_{i-1}]=\Var\{V_0^\pi(S_0)\}$, and since $\E[\varepsilon_{i,t}\mid\G_{i,t}^{+}]=0$, the kernel property gives $\E[\varepsilon_{i,t}^2\mid\G_{i,t}^{+}]=\sigma_t^2(\Hh_{i,t},A_{i,t})$.
Hence
\[
  \E[(\phi_i^\pi)^2\mid\F_{i-1}]=\Var\{V_0^\pi(S_0)\}+\sum_{t=0}^{H-1}\gamma^{2t}\E\!\left[ W_{i,t}^2\sigma_t^2(\Hh_{i,t},A_{i,t})  \mid\F_{i-1} \right].
\]

Conditional on $\F_{i-1}$, $(\Hh_{i,t},A_{i,t})$ has law
\[
  \Pp_{b_i}(dh_t,da_t)=\mu_0(ds_0)\prod_{s=0}^{t}b_{i,s}(a_s\mid h_s,\F_{i-1})\prod_{s=0}^{t-1}P_s(dr_s,ds_{s+1}\mid h_s,a_s),
\]
and $\Pp^\pi$ is defined in the same way with $\pi_s$ in place of $b_{i,s}$; both use the same $\mu_0$ and kernels $P_s$ of Section~2.
By the overlap condition $\pi_s(a\mid h)\le K_\rho b_{i,s}(a\mid h,\F_{i-1})$ in Assumption~1, $\Pp^\pi\ll\Pp_{b_i}$ with
\[
  \frac{d\Pp^\pi}{d\Pp_{b_i}}(h_t,a_t)=\prod_{s=0}^{t}\frac{\pi_s(a_s\mid h_s)}{b_{i,s}(a_s\mid h_s,\F_{i-1})}=W_{i,t}.
\]
Changing measure from $\Pp_{b_i}$ to $\Pp^\pi$ therefore gives
\[
  \E\!\left[W_{i,t}^2\sigma_t^2(\Hh_{i,t},A_{i,t})\mid\F_{i-1}\right]=\E^\pi\!\left[\sigma_t^2(\Hh_t,A_t)\prod_{s=0}^{t}\frac{\pi_s(A_s\mid\Hh_s)}   {b_{i,s}(A_s\mid\Hh_s,\F_{i-1})}\right],
\]
where $\E^\pi$ integrates over an independent target trajectory with the logging policy held fixed.

Along target trajectories, overlap gives $b_{i,s}(A_s\mid\Hh_s,\F_{i-1})\ge \pi_s(A_s\mid\Hh_s)/K_\rho>0$ almost surely.
Uniform convergence in probability gives the same lower bound for $b_s(A_s\mid\Hh_s)$ and implies convergence in probability of the ratios under the joint law of the logging data and target trajectory.
The integrands are uniformly bounded, so they converge in $L^1$. Integrating over the target trajectory and changing measure back to $b$ yields
\[
  \E[(\phi_i^\pi)^2\mid\F_{i-1}]
  \longrightarrow V_{\rm eff}(b)
  \qquad\text{in }L^1,
\]
with $V_{\rm eff}(b)$ as in (27).
The Ces\`aro averages have the same limit, which equals $V_{\rm or}$ by Assumption~2.

The condition $n^{-1}\sum_{i=1}^n\E[C_i(e-c_0^\top f)^2\mid\F_{i-1}]\xrightarrow{p}0$ in Corollary~1 is exactly $\Gamma(c_0)=0$ by the definition of $\Gamma$ in Proposition~3.
By the proof of Proposition~3, $0\le\Gamma(c^*)\le\Gamma(c_0)=0$. 
Thus
\[
  V_{\rm cal}=V_{\rm or}+\Gamma(c^*)=V_{\rm eff}(b).
\]
\end{proof}

\begin{proof}[Proof of Proposition~5]
Since $\delta_m>0$ for every $m$, the ridge-adjusted matrix $\widehat\Omega_{i-1}(\theta_0)$ is positive definite whenever it is used.
By \eqref{eq:S-second-moment} and $\delta_m\to0$, $\widehat\Omega_{i-1}(\theta_0)-\Omega\xrightarrow{p}0$.
Let $g(M)=M^{-1}e_1/\|M^{-1}e_1\|$, so that $\widehat a_{i-1}(\theta_0)=g\{\widehat\Omega_{i-1}(\theta_0)\}$ for $i>i_0$ and $u^*=g(\Omega)$.
On $\mathcal K=\{M=M^\top:\lambda_{\min}(M)\ge\kappa_0/2,\ \|M\|\le K_G^2+\delta_1\}$,
\[
  \|M^{-1}-N^{-1}\|\le(2/\kappa_0)^2\|M-N\|,
  \qquad
  \|M^{-1}e_1\|\ge(K_G^2+\delta_1)^{-1},
\]
so $g$ is Lipschitz on $\mathcal K$.
Since $\Omega\in\mathcal K$ almost surely and $\Pp\{\widehat\Omega_{i-1}(\theta_0)\in\mathcal K\}\to1$, we obtain $\widehat a_{i-1}(\theta_0)\xrightarrow{p}u^*$.

Write $Y_i=G_i(\theta_0)$ and $\Delta_{i-1}=\widehat a_{i-1}(\theta_0)-u^*$.
By boundedness and convergence in probability, $\E\|\Delta_{i-1}\|^2\to0$.
To allow for an $\F_\infty$-measurable limiting direction, fix $m$ and set $u^{(m)}=\E[u^*\mid\F_m]$.
Since $\|u^*\|=1$ and $\F_\infty=\sigma(\bigcup_m\F_m)$, $u^{(m)}\to u^*$ in $L^2$ as $m\to\infty$.

For $n>m$, adding and subtracting $u^{(m)}$ gives
\[
\frac{1}{\sqrt n}\sum_{i=1}^n\Delta_{i-1}^\top Y_i
=\frac{1}{\sqrt n}\sum_{i=1}^m\Delta_{i-1}^\top Y_i+ B_{n,m}+ (u^{(m)}-u^*)^\top Z_{n,m},
\]
where
\[
B_{n,m}=\frac{1}{\sqrt n}\sum_{i=m+1}^n \{\widehat a_{i-1}(\theta_0)-u^{(m)}\}^\top Y_i,\qquad Z_{n,m}=\frac{1}{\sqrt n}\sum_{i=m+1}^n Y_i .
\]
The first term tends to zero in $L^1$ for each fixed $m$.
For $i>m$, the coefficient of $Y_i$ in $B_{n,m}$ is $\F_{i-1}$-measurable. By martingale orthogonality,
\[
\E[B_{n,m}^2]\le \frac{K_G^2}{n}\sum_{i=m+1}^n \E\|\widehat a_{i-1}(\theta_0)-u^{(m)}\|^2 .
\]
For fixed $m$, the average on the right converges to $\E\|u^*-u^{(m)}\|^2$ by $L^2$ convergence and Ces\`aro averaging.
Martingale orthogonality also gives $\E\|Z_{n,m}\|^2\le K_G^2$.
Thus, by Cauchy--Schwarz and the triangle inequality,
\[
\limsup_{n\to\infty}\E\left|\frac{1}{\sqrt n}\sum_{i=1}^n\Delta_{i-1}^\top Y_i\right|\le 2K_G\bigl(\E\|u^*-u^{(m)}\|^2\bigr)^{1/2}.
\]
Letting $m\to\infty$ proves the first assertion in (29).

For the second assertion, the difference of squares satisfies
\[
\frac1n\sum_{i=1}^n\left|L_i(\theta_0)^2-\{(u^*)^\top G_i(\theta_0)\}^2\right|\le 2K_G^2\frac1n\sum_{i=1}^n\|\Delta_{i-1}\|.
\]
The right-hand side converges to zero in $L^1$ by Cauchy--Schwarz and Ces\`aro averaging.
By \eqref{eq:S-second-moment},
\[
  \frac1n\sum_{i=1}^n L_i(\theta_0)^2\xrightarrow{p} (u^*)^\top\Omega u^*=s^2.
\]
\end{proof}

\begin{proof}[Proof of Theorem~2]
Write $L_i=L_i(\theta_0)$ and let
\[
  U_n=n^{-1/2}\sum_{i=1}^n L_i,\qquad J_n=n^{-1}\sum_{i=1}^n L_i^2,\qquad\ell_n(\beta)=\sum_{i=1}^n\log(1+\beta L_i).
\]
By Proposition~5, $U_n=(u^*)^\top Z_n+o_p(1)$ and $J_n\xrightarrow{p}s^2$, where $Z_n=n^{-1/2}\sum_{i=1}^n G_i(\theta_0)$.
By \eqref{eq:S-clt}, $(u^*)^\top Z_n=O_p(1)$, and hence $U_n=O_p(1)$.

Let $I_n=\{\beta:|\beta|\le n^{-1/2}\log n\}$, which is contained in $\mathcal B=[-\eta/K_L,\eta/K_L]$ of Section~3.3 whenever $n^{-1/2}\log n\le\eta/K_L$.
Since $|L_i|\le K_L$ and $1+\beta L_i\ge 1-\eta$ on $\mathcal B$, $\sup_{\beta\in\mathcal B}|\ell_n'''(\beta)|=O(n)$.
Taylor expansion at zero gives, uniformly for $|u|\le\log n$,
\[
  \ell_n(u/\sqrt n)=uU_n-\tfrac12 u^2J_n+O\!\left(n^{-1/2}(\log n)^3\right).
\]
By continuity and positivity of $\omega$ at zero, $\omega(u/\sqrt n)=\omega(0)\{1+o(1)\}$ uniformly on this range.
Completing the square and changing variables to $u=\sqrt n\,\beta$ therefore gives
\[
  \int_{I_n}e^{\ell_n(\beta)}\omega(\beta)\,d\beta = \omega(0)\sqrt{\frac{2\pi}{nJ_n}}\, \exp\!\left(\frac{U_n^2}{2J_n}\right)\{1+o_p(1)\}.
\]
Indeed, the Gaussian kernel in $u$ has center $U_n/J_n=O_p(1)$ and variance $J_n^{-1}\xrightarrow{p}s^{-2}<\infty$, so truncation to $\{u:|u|\le\log n\}$ omits an $o_p(1)$ fraction of its mass.

For the tail, $-\ell_n''(\beta)\ge nJ_n/(1+\eta)^2$ on $\mathcal B$, so with $u=\sqrt n\,\beta$,
\[
  \ell_n(\beta) \le uU_n-\frac{J_nu^2}{2(1+\eta)^2}.
\]
On the event $\{J_n\ge\kappa_0/2\}\cap\{|U_n|\le\kappa_0\log n/(8(1+\eta)^2)\}$, whose probability tends to one because $J_n\xrightarrow{p}s^2\ge\kappa_0$ and $U_n=O_p(1)$, every $\beta\in\mathcal B\setminus I_n$ satisfies $|u|>\log n$ and hence
\[
  \ell_n(\beta)\le|u||U_n|-\frac{\kappa_0u^2}{4(1+\eta)^2}\le-\frac{\kappa_0u^2}{8(1+\eta)^2}\le-\frac{\kappa_0(\log n)^2}{8(1+\eta)^2}.
\]
Since $\varpi$ has total mass one, the tail integral is $o_p(n^{-1/2})$.

Combining the two integrals, taking logarithms, and using $J_n\xrightarrow{p}s^2$ and $u^*=sa^*$ with $s=\|a^*\|^{-1}$ yields
\[
  2\log E_n(\theta_0)+\log n-C_{\varpi}=\frac{U_n^2}{J_n}+o_p(1)=\{(a^*)^\top Z_n\}^2+o_p(1).
\]
Finally, the block inverse formula gives
\[
  (a^*)^\top Z_n = \frac{Z_{\Psi,n}-\xi^\top\Omega_C^{-1}Z_{C,n}}{\sqrt{V_{\rm cal}}}.
\]
Therefore, by \eqref{eq:S-profile},
\[
  \{(a^*)^\top Z_n\}^2=\frac{(Z_{\Psi,n}-\xi^\top\Omega_C^{-1}Z_{C,n})^2}{V_{\rm cal}}
  =-2\log\frac{\mathcal R_n(\theta_0)}{\mathcal R_n(\widehat\theta_{\rm EL})}+o_p(1),
\]
which proves (30).
\end{proof}

\begin{proof}[Proof of Theorem~3]
Write $d=\theta-\theta_0$, $Y_i=G_i(\theta_0)$, $a_i(\theta)=\widehat a_{i-1}(\theta)$, and $w_n=\sqrt{V_{\rm cal}\log n/n}$. Then
\[
  \sum_{i=1}^n L_i(\theta)=T_n(\theta)-ndA_n(\theta),
  \qquad
  T_n(\theta)=\sum_{i=1}^n a_i(\theta)^\top Y_i,\quad
  A_n(\theta)=\frac1n\sum_{i=1}^n a_i(\theta)^\top e_1.
\]

For $m=i-1\ge i_0$, that is, after the first $i_0$ episodes in which $\widehat a_{i-1}=e_1$ by (17), let $\bar Y_m=m^{-1}\sum_{j=1}^mY_j$ and $B_m=\sum_{j=1}^m(Y_j-\bar Y_m)(Y_j-\bar Y_m)^\top$.
By \eqref{eq:S-second-moment} and $\bar Y_m\xrightarrow{p}0$, $B_m/m\xrightarrow{p}\Omega$.
Moreover, $B_m$ is nondecreasing in the positive semidefinite order, so $\lambda_{\min}(B_m)\ge1$ eventually almost surely.
Since $G_j(\theta)=Y_j-de_1$, the ridge-regularized matrix $\widehat\Omega_m(\theta)$ in (17) decomposes as
\[
  \widehat\Omega_m(\theta)=\frac1m\sum_{j=1}^m(Y_j-de_1)(Y_j-de_1)^\top+\delta_mI
  =B_m/m+(\bar Y_m-de_1)(\bar Y_m-de_1)^\top+\delta_m I.
\]
Fix $0<\kappa<\kappa_0$, so that $\kappa<\lambda_{\min}(\Omega)$ almost surely, and define the set of regular indices
\[
  \mathcal I_{\rm reg}=\bigl\{i>i_0:\lambda_{\min}(B_{i-1}/(i-1))\ge\kappa\bigr\}.
\]
The event $\{i\in\mathcal I_{\rm reg}\}$ is $\F_{i-1}$-measurable and does not depend on $\theta$, since $B_m$ is also the centered second-moment matrix of $G_j(\theta)$.
As $B_m/m\xrightarrow{p}\Omega$ and $\lambda_{\min}(\Omega)\ge\kappa_0>\kappa$, $\Pp(i\notin\mathcal I_{\rm reg})\to0$.
By Ces\`aro averaging and Markov's inequality,
\[
  \frac1n\sum_{i=1}^n\one\{i\notin\mathcal I_{\rm reg}\}\xrightarrow{p}0 .
\]

Let $D$ be the diameter of $\Theta$.
At regular indices, $\kappa\le\lambda_{\min}\{\widehat\Omega_m(\theta)\}$ and $\lambda_{\max}\{\widehat\Omega_m(\theta)\}\le K_G^2+(K_G+D)^2+\delta_1$, and $\partial_\theta\widehat\Omega_m(\theta)$ has norm at most $2(K_G+D)$.
Hence $a_i(\theta)$ is continuously differentiable on $\Theta$ with $\|\partial_\theta a_i(\theta)\|\le K_1$ for a constant $K_1$, and $\partial_\theta a_i(\theta)$ is $\F_{i-1}$-measurable.
Let $R_n(\theta)$ be the sum of $a_i(\theta)^\top Y_i$ over regular $i\le n$. By martingale orthogonality, $\E R_n(\theta_0)^2\le nK_G^2$ and $\E\{\partial_\theta R_n(\theta)\}^2\le nK_1^2K_G^2$ for every $\theta$.
Since $\sup_\theta|R_n(\theta)|\le|R_n(\theta_0)|+\int_\Theta|\partial_\theta R_n(\theta)|\,d\theta$, Fubini's theorem and the Cauchy--Schwarz inequality give
\[
  \E\sup_{\theta\in\Theta}|R_n(\theta)|
  \le\{\E R_n(\theta_0)^2\}^{1/2}+\int_\Theta\bigl[\E\{\partial_\theta R_n(\theta)\}^2\bigr]^{1/2}d\theta
  \le\sqrt n\,K_G(1+DK_1),
\]
so $\sup_{\theta\in\Theta}|R_n(\theta)|=O_p(\sqrt n)$ by Markov's inequality.

For the nonregular indices with $\lambda_{\min}(B_m)\ge1$, $\|\widehat\Omega_m(\theta)^{-1}\|\le m$ gives a Lipschitz bound of order $O(m^3)$. 
A grid of mesh $n^{-5}$ thus gives interpolation error $O(n^{-1})$ for their sum.
Let $\mathcal I_{\rm nr}=\{i>i_0:\lambda_{\min}(B_{i-1})\ge1,\ i\notin\mathcal I_{\rm reg}\}$, $N_i=\sum_{j\le i}\one\{j\in\mathcal I_{\rm nr}\}$, and define the capped sum
\[
  \widetilde T_n(\theta)=\sum_{i=1}^n\one\{i\in\mathcal I_{\rm nr},\ N_i\le\lfloor\epsilon n\rfloor\}\,a_i(\theta)^\top Y_i ,
\]
whose indicators are $\F_{i-1}$-measurable.
Since $N_n/n\xrightarrow{p}0$,
\[
  \Pp\Bigl\{\widetilde T_n(\theta)=\sum_{i\le n,\,i\in\mathcal I_{\rm nr}}a_i(\theta)^\top Y_i\ \text{for all }\theta\in\Theta\Bigr\}
  \ge\Pp(N_n\le\lfloor\epsilon n\rfloor)\to1 .
\]
The summands of $\widetilde T_n(\theta)$ are martingale differences bounded by $K_L$, at most $\lfloor\epsilon n\rfloor$ of which are nonzero, so the Azuma--Hoeffding inequality with predictable bounds gives, at each grid point,
\[
  \Pp\bigl\{|\widetilde T_n(\theta)|\ge h\sqrt{n\log n}\bigr\}
  \le2\exp\Bigl(-\frac{h^2n\log n}{2\epsilon nK_L^2}\Bigr)
  =2n^{-h^2/(2K_L^2\epsilon)} .
\]
For any $h>0$, choosing $\epsilon$ sufficiently small makes the union bound over $O(n^5)$ points tend to zero. 
The warm-up and the indices with $\lambda_{\min}(B_m)<1$ contribute $O_p(1)$ uniformly.
Consequently,
\[
  \sup_{\theta\in\Theta}|T_n(\theta)| =o_p(\sqrt{n\log n}).
\]

At regular indices, the eigenvalue bounds on $\widehat\Omega_m$ bound the first coordinate of the direction away from zero, uniformly in $\theta$. 
All directions after warm-up have positive first coordinate. 
Thus $\inf_{\theta\in\Theta}A_n(\theta)\ge c$ with probability tending to one for some $c>0$. For $|d|\ge Mw_n$, the score sum then has sign opposite to $d$ and magnitude at least $cn|d|/2$, uniformly with probability tending to one. 
Integrating over bets of that sign with $k|d|\le|\beta|\le2k|d|$ gives
\[
  \log E_n(\theta)\ge c_1nd^2+\log(c_2|d|).
\]
Indeed, by continuity and positivity of $\omega$ at zero, there exist $\beta_0,\omega_0>0$ with $\omega\ge\omega_0$ on $[-\beta_0,\beta_0]\subseteq\mathcal B$.
Take $k\le\min\{\beta_0/(2D),\,c/(16CK_L^2)\}$, where $\log(1+z)\ge z-Cz^2$ for $|z|\le\eta$.
For these bets, $\sum_i\log\{1+\beta L_i(\theta)\}\ge kcnd^2/2-4Ck^2K_L^2nd^2\ge kcnd^2/4$, and their prior mass is at least $\omega_0k|d|$; this gives the display with $c_1=kc/4$ and $c_2=\omega_0k$.
Taking $M>1$ sufficiently large excludes all $|d|\ge Mw_n$ with probability tending to one.

For $\theta\in\Theta$ with $|\theta-\theta_0|\le Mw_n$, the derivative bound at regular indices and the unit norm of all directions give
\[
  \frac1n\sum_{i=1}^n\|a_i(\theta)-a_i(\theta_0)\|
  \le K_1Mw_n
  +\frac2n\sum_{i=1}^n\one\{i\notin\mathcal I_{\rm reg}\}
  =o_p(1).
\]
The bound is uniform over this neighborhood. 
By Proposition~5, boundedness, and $L_i(\theta)=a_i(\theta)^\top(Y_i-de_1)$, it follows that, uniformly over the same neighborhood,
\[
  A_n(\theta)=sV_{\rm cal}^{-1/2}+o_p(1),\qquad
  J_n(\theta):=\frac1n\sum_{i=1}^n L_i(\theta)^2=s^2+o_p(1).
\]
Write $x=d/w_n$ and $U_n(\theta)=n^{-1/2}\sum_iL_i(\theta)=n^{-1/2}T_n(\theta)-\sqrt n\,dA_n(\theta)$.
Since $\sup_\theta|T_n(\theta)|=o_p(\sqrt{n\log n})$ and $\sqrt n\,d=x\{V_{\rm cal}\log n\}^{1/2}$, we have $U_n(\theta)=-sx\sqrt{\log n}+o_p(\sqrt{\log n})$ uniformly for $|x|\le M$.

The Laplace expansion in the proof of Theorem~2 applies uniformly here.
On $\{\beta:|\sqrt n\,\beta|\le\log n\}$, the Taylor remainder is $O(n^{-1/2}(\log n)^3)$ and the Gaussian centers $U_n(\theta)/J_n(\theta)$ are uniformly $O_p(\sqrt{\log n})$.
The curvature bound controls the remaining integral. 
Hence, uniformly for $|x|\le M$,
\[
  2\log E_n(\theta)+\log n
  =\frac{U_n(\theta)^2}{J_n(\theta)}
   +2\log\omega(0)+\log(2\pi)-\log J_n(\theta)+o_p(1).
\]
Since $J_n(\theta)=s^2+o_p(1)$ uniformly and $s^2\ge\kappa_0$, the definition of $C_{\varpi}$ in Theorem~2 gives
\[
  2\log E_n(\theta)+\log n =\frac{U_n(\theta)^2}{J_n(\theta)}+C_{\varpi}+o_p(1) =x^2\log n+o_p(\log n),
\]
uniformly for $|x|\le M$.
For any $0<\varepsilon<\min\{1,M-1\}$, the fixed threshold $2\log(1/\alpha)$ therefore retains all $|x|\le1-\varepsilon$ and excludes all $1+\varepsilon\le|x|\le M$ with probability tending to one.
Together with localization, this gives
\[
  2(1-\varepsilon)w_n\le\mathrm{Width}_n\le2(1+\varepsilon)w_n
\]
with probability tending to one. 
Letting $\varepsilon$ be arbitrarily small proves (31).
\end{proof}

\clearpage
\section{Algorithm}
\label{app:alg}
\begin{algorithm}[htbp]
\caption{MEL-OPE: Martingale Empirical Likelihood for Off-Policy Evaluation}
\label{alg:mel-cs}
\begin{algorithmic}[1]
\Require
\Statex A stream of episodes collected under behavior policies $b_{i,t}$; target policy $\pi$; error level $\alpha$; target width $w^\star$; candidate set $\Theta$; features $f$; tuning constants $(i_0,\delta_m)$.
\State Initialize $M_0(\theta,\beta)=1$ in (13) for all $\theta\in\Theta$ and $\beta\in\mathcal B$.
\For{$i=1,2,\ldots$}
  \State Fit $q_{i-1,t}$ on episodes $j<i$ and set $v_{i-1,t}$ by (5). \Comment{\textit{Predictable DR Scores}}
  \State Observe episode $O_i$ with $A_{i,t}\sim b_{i,t}(\cdot\mid\Hh_{i,t},\F_{i-1})$.
  \State Compute $\rho_{i,t}$, $W_{i,t}$ by (4) and $\Psi_i(q)$ by (6).
  \State Compute $C_i(f)$ by (7). \Comment{\textit{Calibration Moments}}
  \For{each $\theta\in\Theta$}
    \If{$i\le i_0$} \Comment{\textit{Efficient Predictable Direction}}
      \State  Set $\widehat a_{i-1}(\theta)=e_1$.
    \Else
      \State Compute $\widehat a_{i-1}(\theta)$ by (17).
    \EndIf
    \State Form $G_i(\theta)$ by (8) and $L_i(\theta)$ by (12). \Comment{\textit{Martingale EL}}
    \State Update $M_i(\theta,\beta)=M_{i-1}(\theta,\beta)\{1+\beta L_i(\theta)\}$ for $\beta\in\mathcal B$.
    \State Compute $E_i(\theta)$ by (15).
  \EndFor
  \State Form $\mathcal C_i$ by (15).
  \If{$\mathcal C_i\neq\emptyset$ and $\mathrm{Width}_i\le w^\star$}
    \State \textbf{stop}
  \EndIf
\EndFor
\Ensure $\{\mathcal C_i\}_{i\ge1}$.
\end{algorithmic}
\end{algorithm}

\section{Additional Experimental Details}
\label{app:experiments}

\subsection{Implementation Details for Synthetic Studies}
For $H\in\{1,\ldots,5\}$, states lie in $\{-1,1\}$, actions and rewards are binary, $\gamma=0.9$, $S_{i,0}$ is uniform, and $A_{i,-1}=R_{i,-1}=0$.
With $(s,a,a',r')=(S_{i,t},A_{i,t},A_{i,t-1},R_{i,t-1})$, the environment, target policy and behavior policy are
\begin{align*}
  \Pp(R_{i,t}=1\mid\cdot)&=\expit(-0.40+0.75s+0.85a+0.30sa+0.25r'-0.20a'),\\
  \Pp(S_{i,t+1}=1\mid\cdot)&=\expit(-0.25+0.65s+0.80a-0.45sa+0.35a'),\\
  \pi_t(1\mid h)&=\expit(0.05+0.22s-0.10r'),\\
  b_{i,t}(1\mid h,\F_{i-1})&=0.4+0.2\,\expit(-0.20+0.40s+0.20r'+0.15t+2U_{i-1}),
\end{align*}
where $U_{i-1}$ is the rescaled average reward of earlier episodes, and $Q_t^\pi$ and $\theta_0$ are computed exactly by backward induction.
The calibration features are the first $r$ entries of $f_t(h,a)=(1,a,sa)^\top$, with $r=2$ for $H=1$, where the moments span at most two dimensions, and $r=3$ otherwise.
We set $q_t=Q_t^\pi-u_1-u_2$, where $u_1=0.65\,c_0^\top f_t$ with $c_0=(0.25,-0.45,0.35)^\top$ lies in the span of the features and $u_2=0.22\,\{r'a+0.5\,s(1-a)\}$ does not.
We set $K_a=1$, $\eta=0.9$, $\delta_m=m^{-1/4}$ and $i_0=8$, take $\varpi$ uniform on $\mathcal B$, approximate the integral in (15) on a uniform grid of 0.01 points in $\mathcal B$, and obtain $K_G$ by enumerating all trajectories.
We evaluate $E_n(\theta)$ on a grid with spacing $0.01$ augmented with $\theta_0$, determine coverage by whether $E_n(\theta_0)<1/\alpha$, and report the mean width over $500$ replications.

\subsection{Implementation Details for Real-Data Applications}
For a policy contrast $\Delta=V^{\pi_1}-V^{\pi_0}$, we replace $G_i(\theta)$ in (8) by
$G_i^{\Delta}(\Delta)=\bigl(\Psi_i^{\pi_1}-\Psi_i^{\pi_0}-\Delta,\ \{C_i^{\pi_1}(f)-C_i^{\pi_0}(f)\}^\top\bigr)^\top$,
where $\Psi_i^{\pi_k}$ and $C_i^{\pi_k}(f)$ are computed on the same episode with target policy $\pi_k$ and its own fitted $q_{i-1}^{\pi_k}$.
By Proposition~1 applied to each $\pi_k$, $\E[G_i^{\Delta}(\Delta)\mid\F_{i-1}]=0$ at the true $\Delta$, so Theorem~1 applies with $\Theta=[-H,H]$, which contains $\Delta$ in its interior because $|\Delta|<H$.
Output tokens are divided by the generation cap $T_{\max}=10000$, which bounds every response length, so that rewards lie in $[0,1]$; the resulting confidence sequences are rescaled back.

Every query in the pool was answered under every sequence of configurations, so the true value of each target policy is the pool mean of its return.
The horizon is $H=1$ for MMLU and HotpotQA and $H=2$ for MuSiQue, with $\gamma=1$.
The reward $R_{i,t}\in\{0,1\}$ is accuracy on MMLU and exact match on MuSiQue and HotpotQA.
The state at each turn consists of $S_{i,t}\in\{-1,1\}$, which equals $1$ if the prompt length (MMLU), the question length (HotpotQA) or the first-hop prompt length (MuSiQue) is at least its pool median, together with, on MMLU and HotpotQA, a covariate $Z\in\{-1,1\}$ indicating a STEM subject or a comparison question, respectively.
The behavior policy is $b_{i,t}(1\mid h,\F_{i-1})=0.4+0.2\,\expit(-0.20+0.40S_{i,t}+0.20R_{i,t-1}+0.15t+2U_{i-1})$, where $R_{i,-1}=0$, $U_0=0$ and $U_{i-1}=2\bar R_{i-1}-1$, with $\bar R_{i-1}$ the average reward over all turns of earlier episodes; it does not use $Z$.

For each $\pi_k$, the working action-value function $q_{i-1}^{\pi_k}$ is fitted separately on episodes $j<i$ by the backward regression of Section~3.1 of the main text.
The calibration features are $f=(1,S,Z)^\top$ on MMLU and HotpotQA and $f_t=(1,S,t)^\top$ on MuSiQue, so $r=3$.
Since these features do not depend on the action, the calibration moment reduces to the control variate $\sum_t\gamma^tW_{i,t-1}(\rho_{i,t}-1)f_t(\Hh_{i,t})$.
Because rewards lie in $[0,1]$ and only one of the two importance weights is nonzero in each episode under the deterministic policies $\pi_1$ and $\pi_0$, the score bound is
\[
K_G(\theta)=\Bigl[\Bigl\{H+\sum_{t=0}^{H-1}K_\rho^{t+1}(H-t)+|\theta|\Bigr\}^2+\sup\|C_i^{\pi_1}(f)-C_i^{\pi_0}(f)\|^2\Bigr]^{1/2}
\]
with $K_\rho=1/0.4$, where the supremum is taken over all action paths in the pool and behavior probabilities in $[0.4,0.6]$.
In each replication, episodes are drawn with replacement, behavior actions are redrawn with a new seed, and coverage is the proportion of replications whose confidence sequence contains the true value.

\subsection{Baselines}
All baselines treat each episode as one round, with importance weight $W_{i,H-1}$ and normalized return $Y_i=\sum_t\gamma^tR_{i,t}/\sum_t\gamma^t$.
This remains valid under adaptive logging because $\E(W_{i,H-1}\mid\F_{i-1})=1$ and $\E(W_{i,H-1}Y_i\mid\F_{i-1})=\theta_0/\sum_t\gamma^t$.
\begin{itemize}
  \item \textbf{Betting-IW} \citep{waudby2024anytime}: the betting confidence sequence of their Theorem~1 on $W_{i,H-1}Y_i$, with $c=1/2$, $\sigma_0^2=1/4$, and a union bound over the two sides.
  \item \textbf{Betting-DR} \citep{waudby2024anytime}: the same construction with doubly robust pseudo-outcomes, using a reward predictor of $(S_{i,0},A_{i,0})$ fitted on earlier episodes.
  \item \textbf{MOPE} \citep{KarampatziakisEtAl2021}: their Algorithm~2 with importance-weighted inputs.
  \item \textbf{Fixed-sample intervals}: Wald DR is $\bar\Psi_n\pm z_{1-\alpha/2}\widehat\sigma/\sqrt n$.
  Joint EL is $\{\theta:-2\log\mathcal R_n(\theta)\le\chi^2_{r+1,1-\alpha}\}$. 
  Betting-IW and Betting-DR use the fixed-time intervals of \citet{waudby2024anytime}.
  MOPE reports its confidence sequence at $n$.
\end{itemize}

\section{Additional Experimental Results}
\label{app:results}
\begin{figure*}[htbp]
\centering
\subfloat[$H=2$]{
    \includegraphics[width=0.24\textwidth]{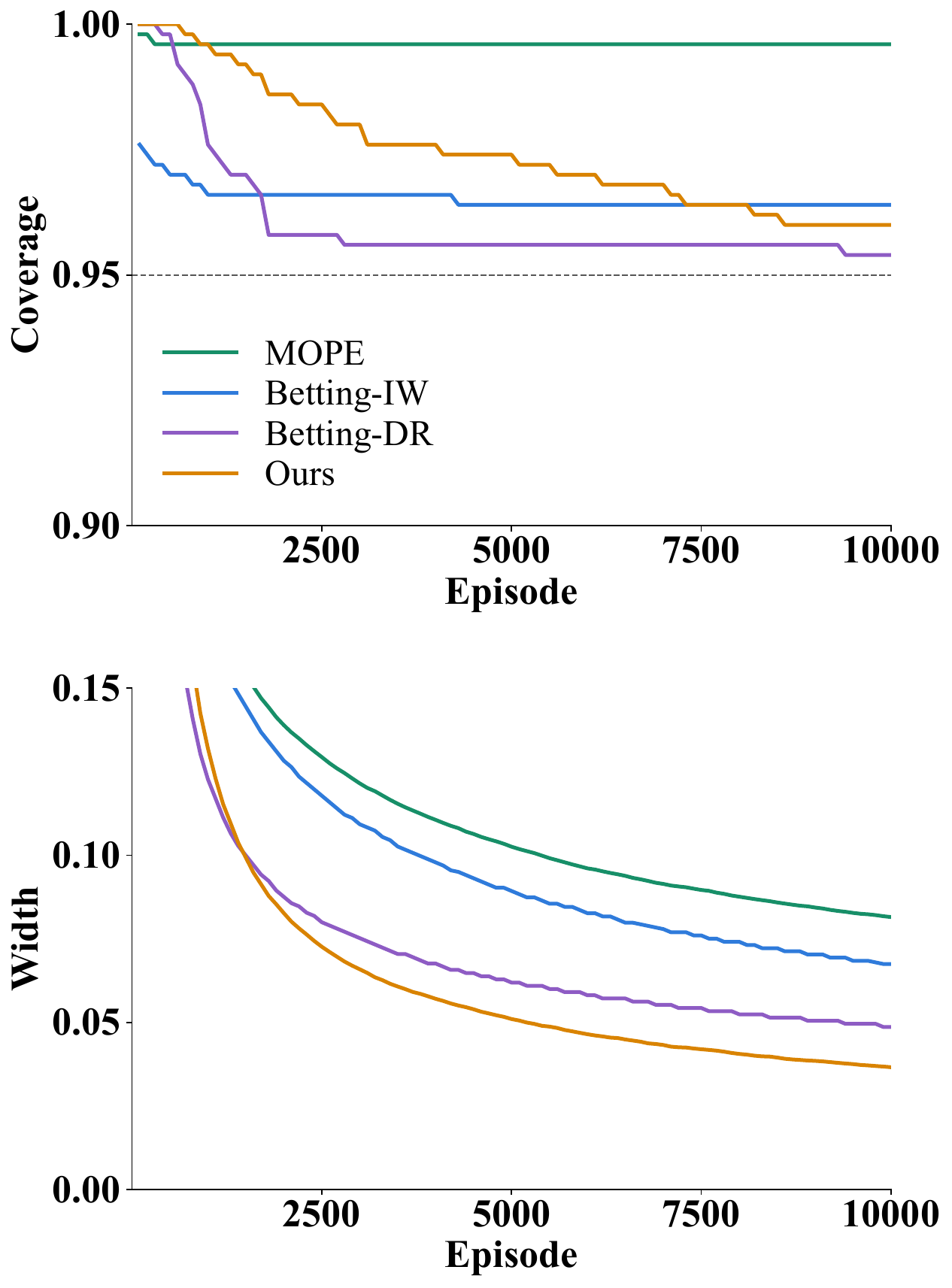}
}
\subfloat[$H=3$]{
    \includegraphics[width=0.24\textwidth]{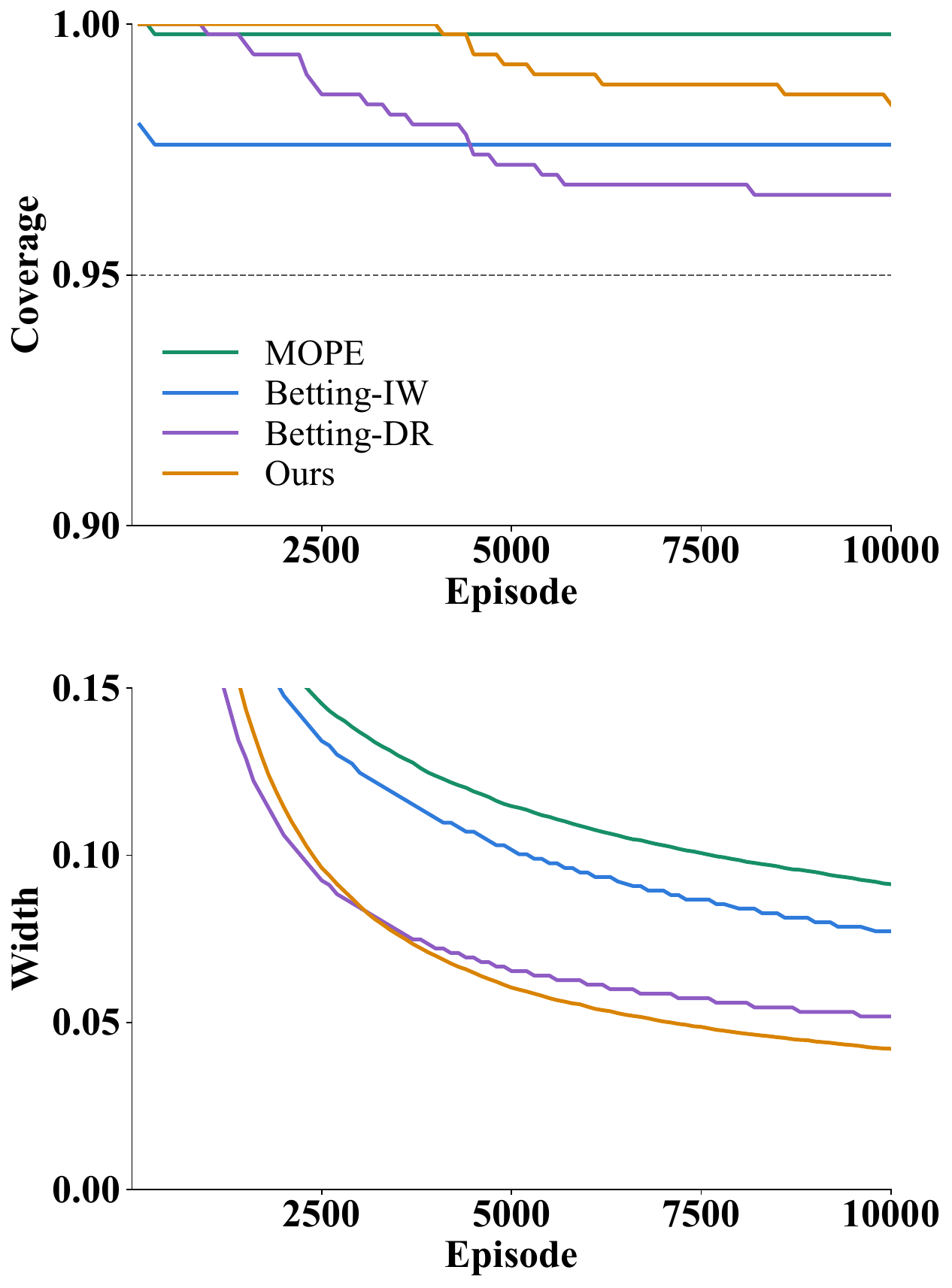}
}
\subfloat[$H=4$]{
    \includegraphics[width=0.24\textwidth]{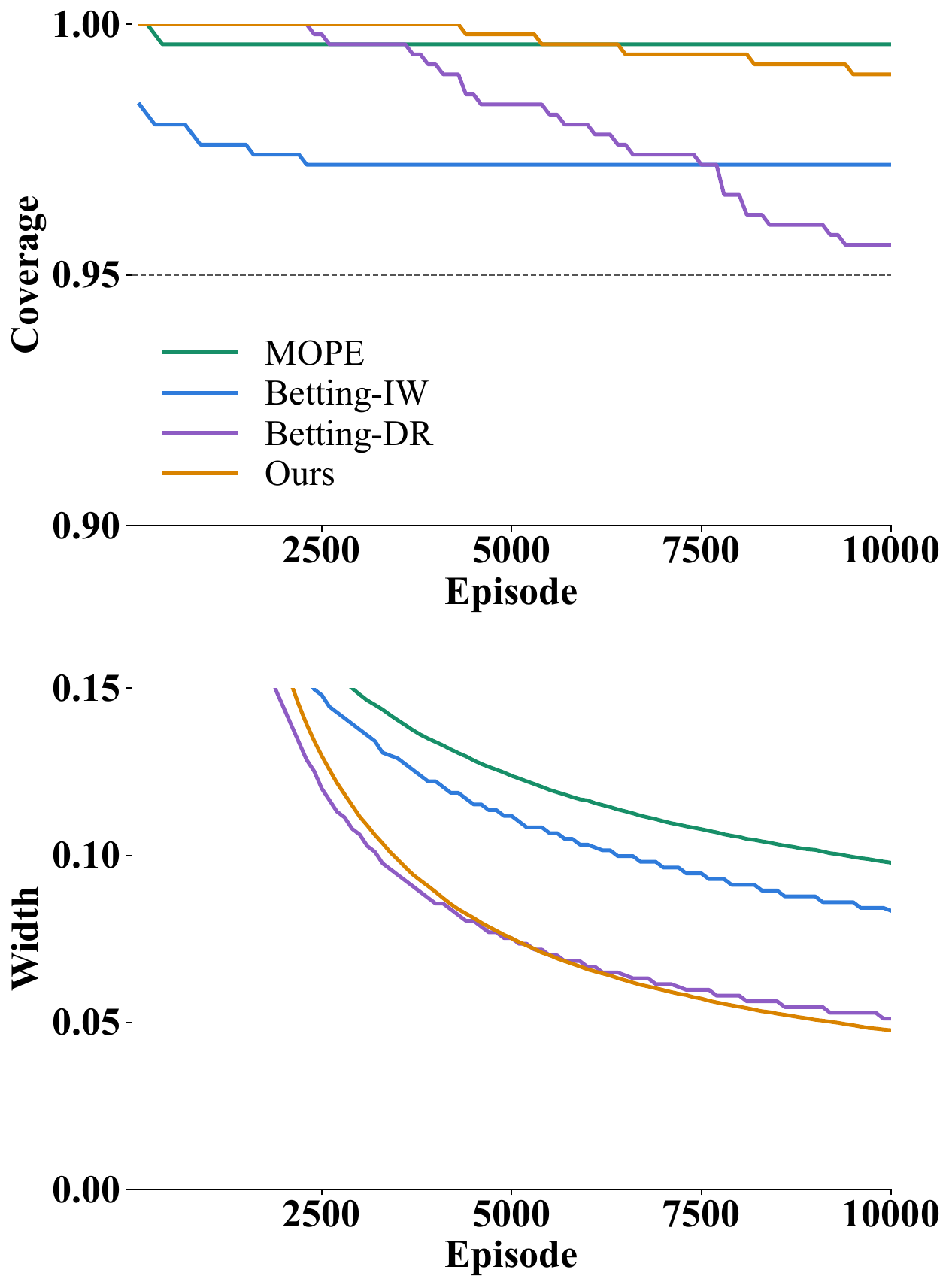}
}
\subfloat[$H=5$]{
    \includegraphics[width=0.24\textwidth]{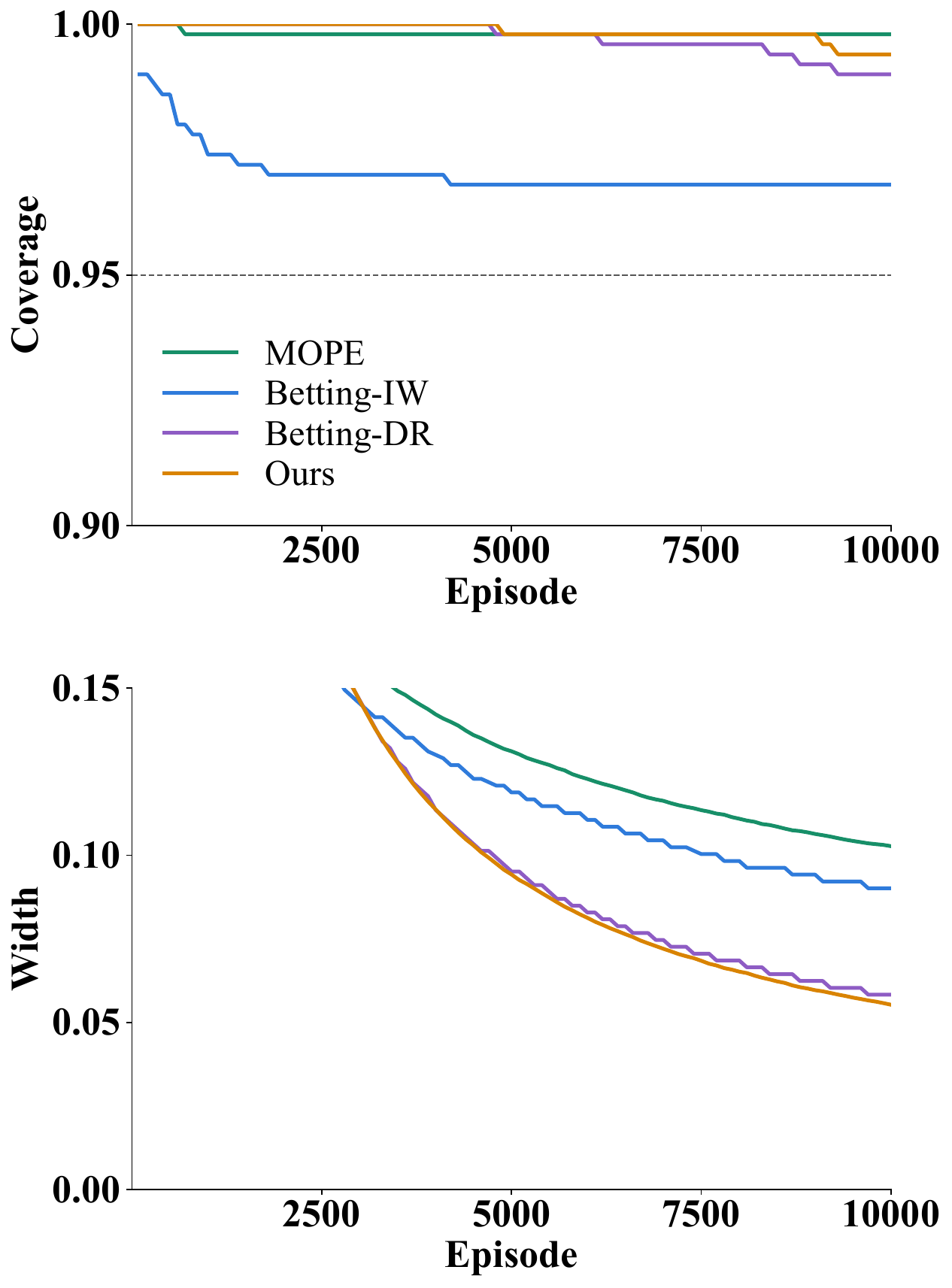}
}
\caption{Effect of the horizon.}
\label{figure:4}
\end{figure*}

\begin{figure*}[htbp]
\centering
\subfloat[Coverage]{
    \includegraphics[width=0.34\textwidth]{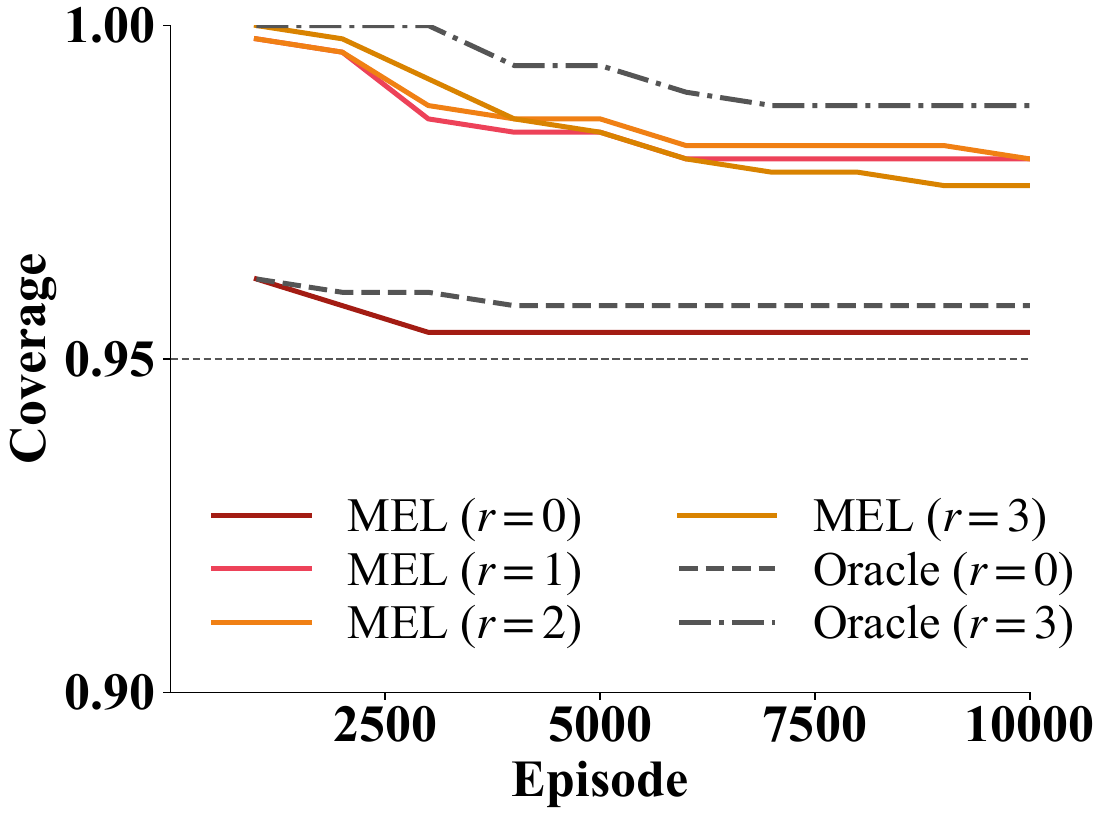}
}
\subfloat[Width]{
    \includegraphics[width=0.34\textwidth]{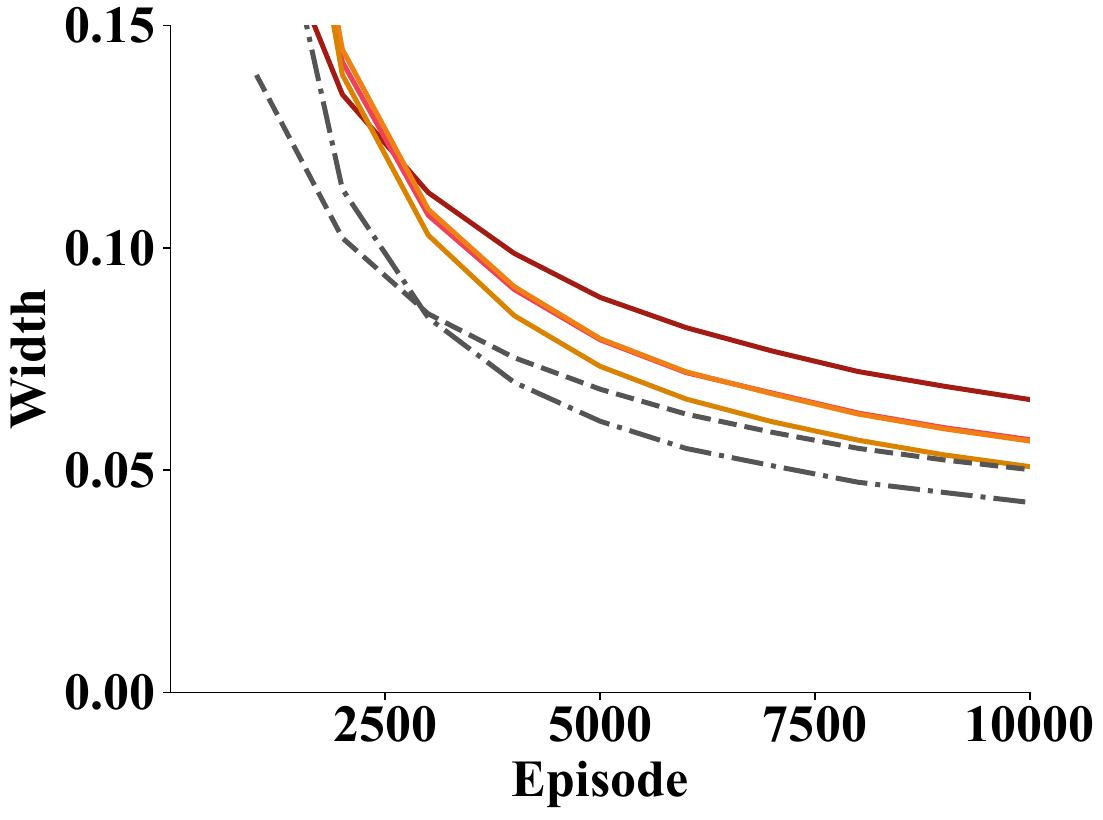}
}
\caption{Ablation of the calibration moments with $H=3$.}
\label{figure:h3_calibration}
\end{figure*}

\begin{figure*}[htbp]
\centering
\subfloat[$q=0$]{%
    \includegraphics[width=0.24\textwidth]{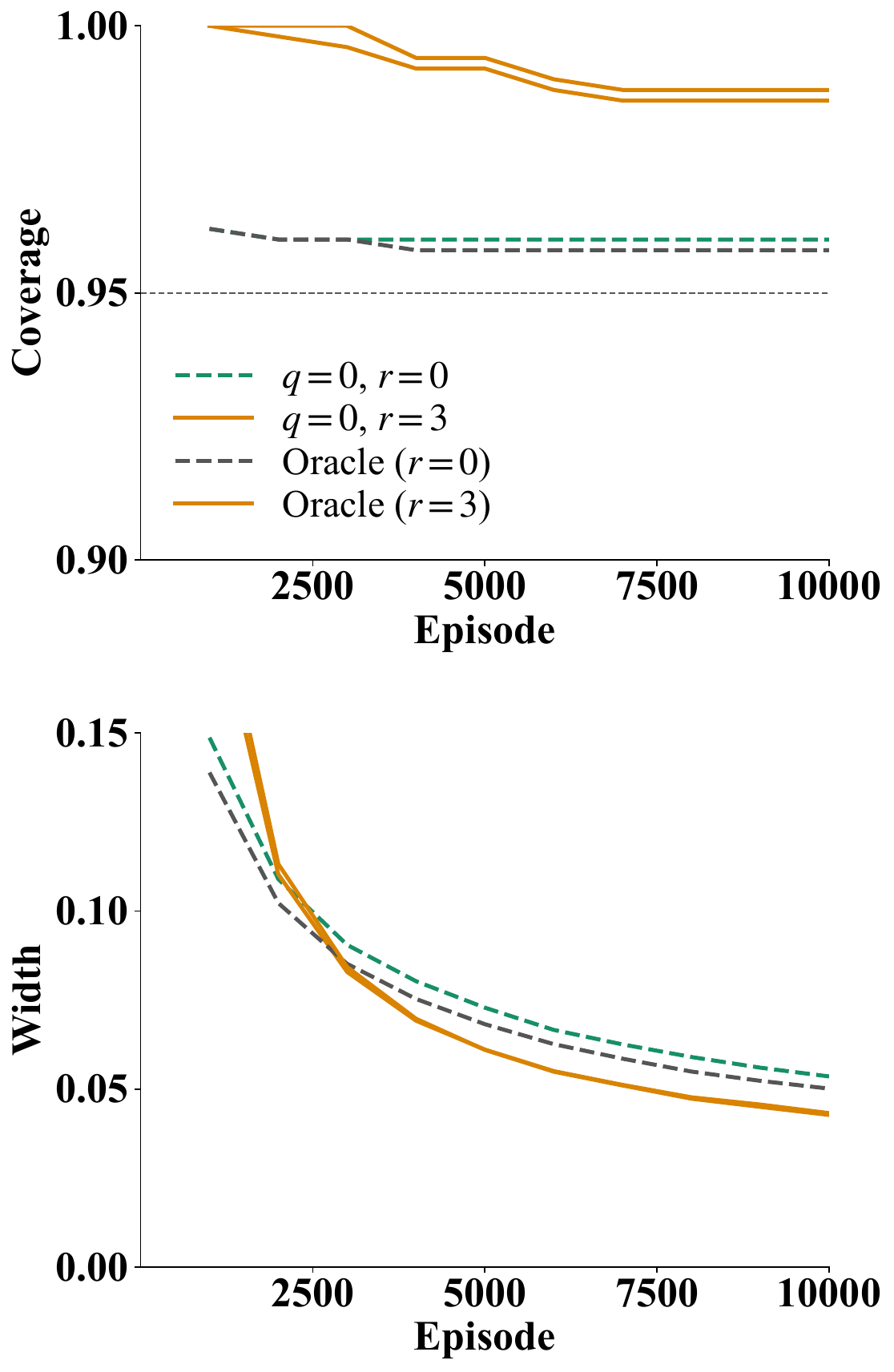}
}
\subfloat[Error partly in span]{%
    \includegraphics[width=0.24\textwidth]{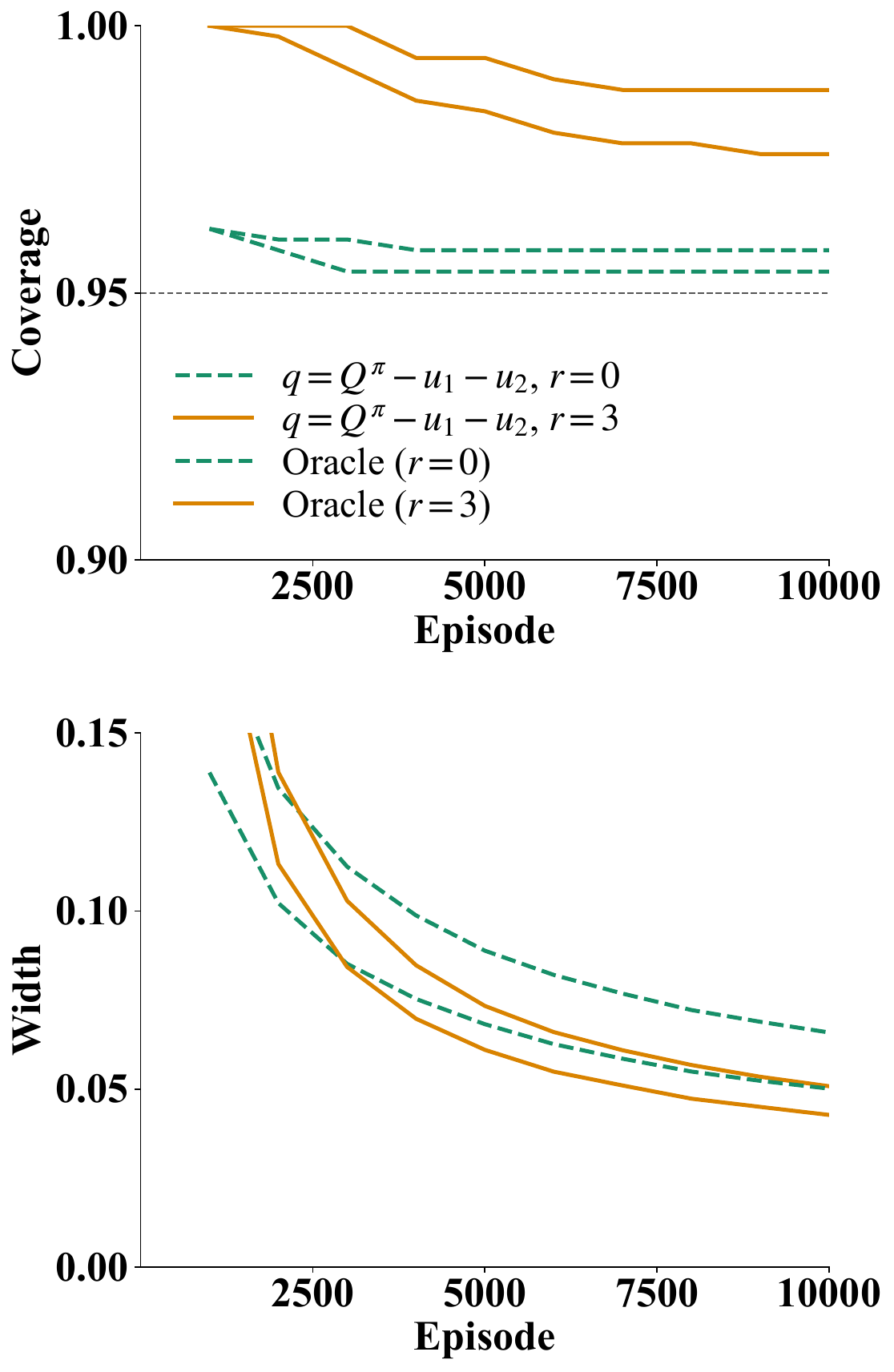}
}
\subfloat[Error in span]{%
    \includegraphics[width=0.24\textwidth]{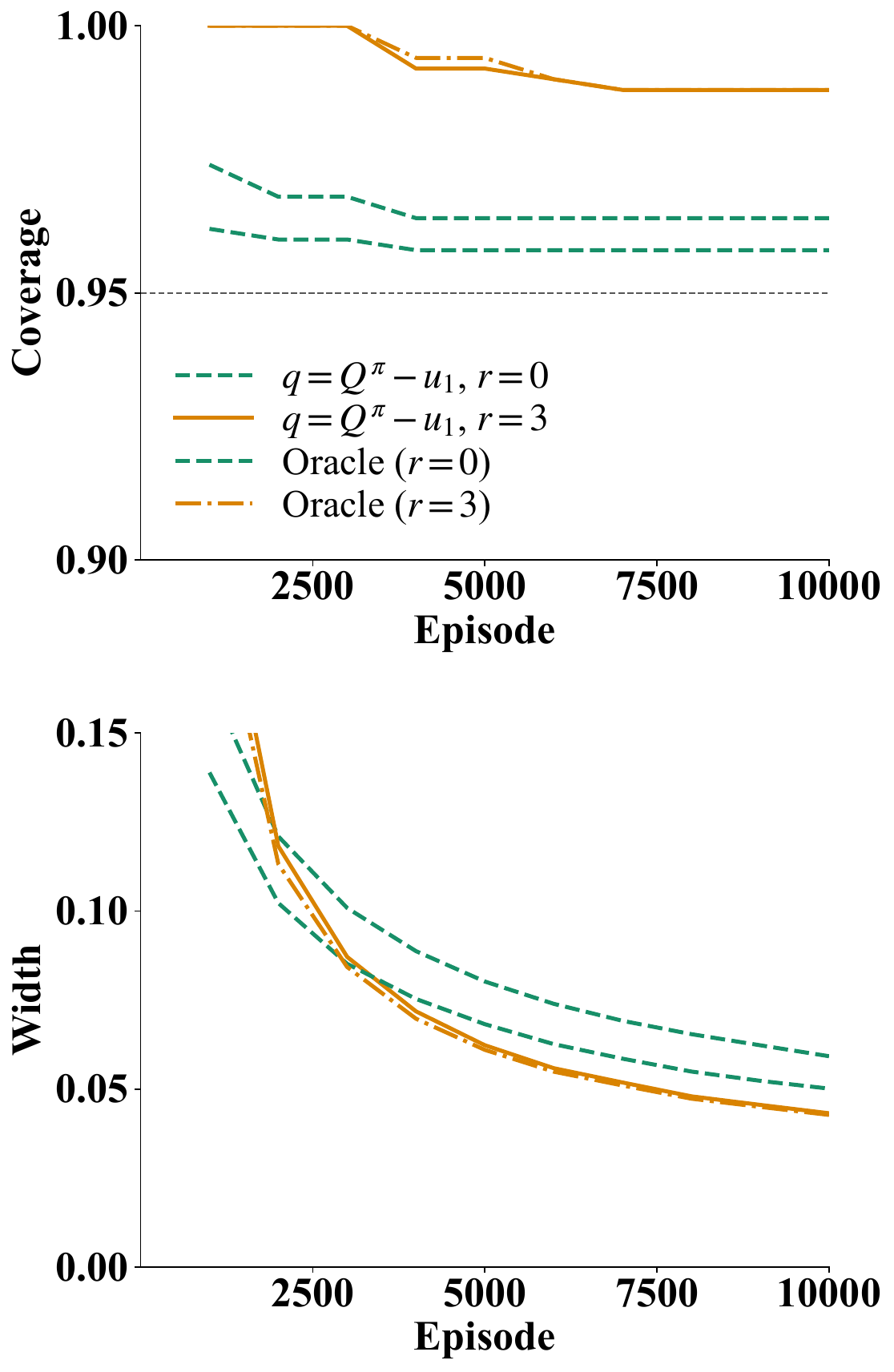}
}
\subfloat[$q=Q^\pi$]{%
    \includegraphics[width=0.24\textwidth]{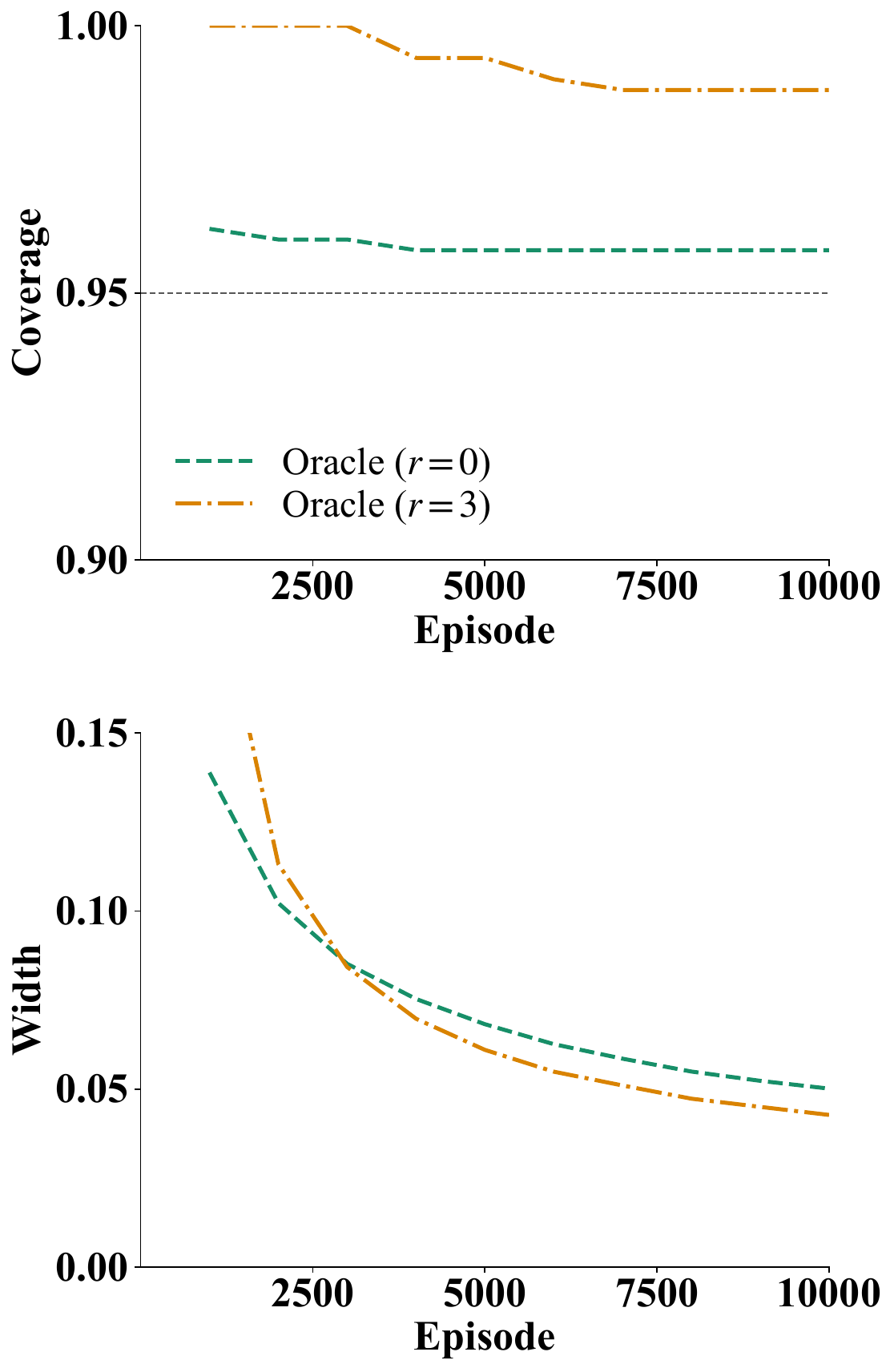}
}
\caption{Robustness to action-value errors with $H=3$.}
\label{figure:ablation-q-H3}
\end{figure*}

\begin{table}[htbp]
\centering
\caption{Fixed-sample inference under adaptive logging ($H=1$, 500 replications, nominal level $0.95$). Coverage is reported with its Monte Carlo standard error.
Width is the mean across replications, reported with its standard deviation.}
\label{tab:fixed-sample}
\small
\setlength{\tabcolsep}{3pt}
\newcommand{\pmv}[1]{_{\scriptscriptstyle\pm#1}}
\resizebox{\textwidth}{!}{%
\begin{tabular}{cccccccc}
\toprule
$n$ & Metric & Wald DR & MOPE & Betting-IW & Betting-DR & Joint EL & Profile EL \\
\midrule
\multirow{2}{*}{1{,}000}
 & Coverage & $0.946\pmv{0.010}$ & $1.000\pmv{0.000}$ & $0.960\pmv{0.009}$ & $0.946\pmv{0.010}$ & $0.940\pmv{0.011}$ & $0.940\pmv{0.011}$ \\
 & Width $\downarrow$ & $0.063\pmv{0.001}$ & $0.136\pmv{0.009}$ & $0.076\pmv{0.007}$ & $0.077\pmv{0.009}$ & $0.083\pmv{0.015}$ & $\mathbf{0.061}\pmv{0.000}$ \\
\midrule
\multirow{2}{*}{5{,}000}
 & Coverage & $0.950\pmv{0.010}$ & $1.000\pmv{0.000}$ & $0.974\pmv{0.007}$ & $0.948\pmv{0.010}$ & $0.960\pmv{0.009}$ & $0.962\pmv{0.009}$ \\
 & Width $\downarrow$ & $0.028\pmv{0.000}$ & $0.079\pmv{0.004}$ & $0.034\pmv{0.003}$ & $0.042\pmv{0.006}$ & $0.037\pmv{0.006}$ & $\mathbf{0.027}\pmv{0.000}$ \\
\midrule
\multirow{2}{*}{10{,}000}
 & Coverage & $0.942\pmv{0.010}$ & $1.000\pmv{0.000}$ & $0.970\pmv{0.008}$ & $0.944\pmv{0.010}$ & $0.956\pmv{0.009}$ & $0.956\pmv{0.009}$ \\
 & Width $\downarrow$ & $0.020\pmv{0.000}$ & $0.063\pmv{0.003}$ & $0.024\pmv{0.002}$ & $0.030\pmv{0.005}$ & $0.026\pmv{0.005}$ & $\mathbf{0.019}\pmv{0.000}$ \\
\bottomrule
\end{tabular}}
\end{table}

\begin{figure*}[htbp]
\centering
\subfloat[Exact Match gain]{%
    \includegraphics[width=0.9\textwidth]{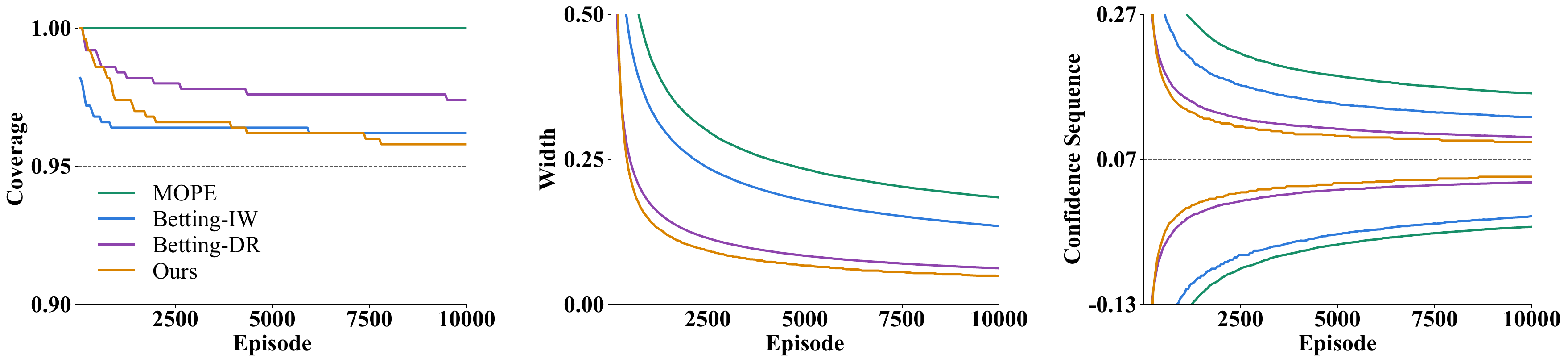}%
}\\
\subfloat[Additional output tokens]{%
    \includegraphics[width=0.9\textwidth]{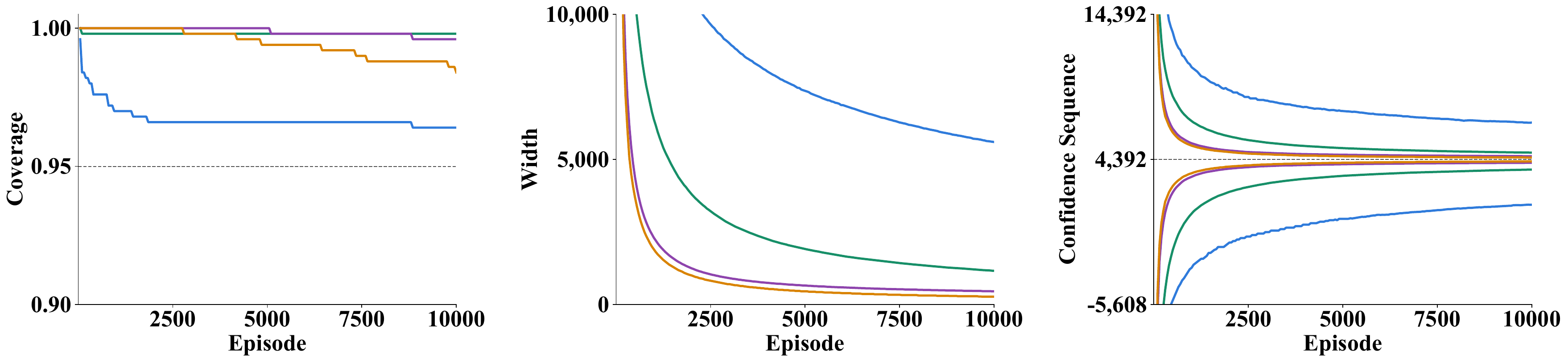}
}
\caption{Anytime-valid inference for thinking versus non-thinking mode of Qwen3.5-9B on MuSiQue.}
\label{figure:musique}
\end{figure*}

\clearpage

\bibliographystyle{plainnat}
\bibliography{references}

\end{document}